\documentclass[11pt]{article}
\usepackage[T1]{fontenc}
\usepackage[utf8]{inputenc}
\usepackage{newtxtext,newtxmath}
\usepackage[a4paper,margin=25mm,headheight=14pt]{geometry}
\usepackage{microtype}
\usepackage{authblk}

\usepackage{amsmath}
\usepackage{titlesec}
\titlespacing*{\section}{0pt}{2.5ex plus .5ex minus .2ex}{1.2ex plus .2ex}
\titlespacing*{\subsection}{0pt}{2ex plus .5ex minus .2ex}{.9ex plus .2ex}
\usepackage{graphicx}
\usepackage[table]{xcolor}
\usepackage{booktabs,longtable,array,tabularx,multirow}
\usepackage{enumitem}
\usepackage{caption,subcaption}
\usepackage{float,placeins}
\usepackage[numbers,sort]{natbib}
\usepackage{xurl}
\usepackage{tikz}
\usetikzlibrary{arrows.meta,positioning,fit}
\usepackage[hidelinks,unicode]{hyperref}
\usepackage{bookmark}
\definecolor{ink}{HTML}{183544}
\definecolor{pale}{HTML}{EFF4F6}

\hypersetup{pdftitle={CompactRaman: Efficient and Accurate Raman Prediction with Tabular Foundation Models},pdfauthor={Charalampos Davalas, Georgios Levantinos, Anastasios Dimitriou, Nikolaos Papanikolaou, Georgios Th. Papadopoulos, Dimitrios Michail}}
\renewcommand{\arraystretch}{1.13}
\newcolumntype{L}[1]{>{\raggedright\arraybackslash}p{#1}}
\setlist{nosep,leftmargin=*}

\newcommand{\best}[1]{{\bfseries\boldmath #1}}

\title{CompactRaman: Efficient and Accurate Raman Prediction with Tabular Foundation Models}

\author[3]{Charalampos Davalas\thanks{Corresponding author. Email: \texttt{cdavalas@hua.gr}. ORCID: 0000-0003-4445-4314.}}
\author[3]{Georgios Levantinos\thanks{Email: \texttt{levantinos@hua.gr}.}}
\author[1,2]{Anastasios Dimitriou\thanks{Email: \texttt{a.dimitriou@inn.demokritos.gr}. ORCID: 0000-0002-1166-0800.}}
\author[1]{Nikolaos~Papanikolaou\thanks{Email: \texttt{n.papanikolaou@inn.demokritos.gr}. ORCID: 0000-0002-4288-6132.}}
\author[3]{Georgios Th. Papadopoulos\thanks{Email: \texttt{g.th.papadopoulos@hua.gr}. ORCID: 0000-0003-1686-421X.}}
\author[3]{Dimitrios Michail\thanks{Email: \texttt{michail@hua.gr}. ORCID: 0000-0002-5316-6704.}}
\affil[1]{Institute of Nanoscience and Nanotechnology, NCSR ``Demokritos'', Athens, Greece}
\affil[2]{Immunoassays/Immunosensors Laboratory, Institute of Nuclear and Radiological Sciences and Technology, Energy and Safety, NCSR ``Demokritos'', Athens, Greece}
\affil[3]{Department of Informatics and Telematics, Harokopio University of Athens, Athens, Greece}
\date{}

\makeatletter
\renewcommand{\@maketitle}{%
  \begin{center}
  {\LARGE\bfseries\@title\par}
  \vspace{0.6em}
  \@author\par
  \end{center}}
\makeatother

\begin{document}
\maketitle
\linespread{1.04}\selectfont
\begin{abstract}
Tabular foundation models (TFMs) predict from labelled examples without dataset-specific training, which makes them attractive for Raman spectroscopy. However, spectra contain many correlated channels, and the resulting wide tables increase GPU memory use, while compressing them may discard predictive information. We examine whether a single linear projection can provide a suitable input for a frozen TFM. We present CompactRaman, which combines principal component analysis (PCA) or partial least squares (PLS) with a frozen TabPFN predictor, and evaluate it on a diverse collection of Raman classification and regression datasets. Both variants require less peak GPU memory than raw spectra on every evaluated target. PCA also achieves the highest average classification accuracy and the lowest average regression error among the compared methods, while PLS is more accurate for bacterial identification. These results show that a simple linear projection can reduce the memory demands of frozen TFMs while improving average predictive performance.
\end{abstract}

\section{Introduction}
Raman spectroscopy supports prediction problems ranging from bacterial identification to chemical quantification~\citep{data_ho_2019,data_lange_2026,georgiev2024}. In both settings, a spectrum is recorded over hundreds to thousands of channels. Neighbouring channels are strongly correlated, and the information relevant to prediction is distributed across overlapping bands. A classifier must distinguish spectral patterns associated with different categories, whereas a regression model must resolve changes associated with a continuous response. Labelled data can also be scarce, and the channels may outnumber the available spectra. Raman prediction therefore calls for models that accommodate wide, correlated inputs across different tasks and sample sizes.

Tabular foundation models (TFMs) address part of this need by reusing pretrained weights across datasets~\citep{tabpfn,tabpfn3,tabiclv2}. Models such as TabPFN receive a table of labelled observations and unlabelled queries and predict the query responses without dataset-specific gradient updates to the backbone~\citep{tabpfn,tabpfn3}. This framework covers both classification and regression and avoids training a new predictor for each dataset. Spectra fit the tabular format directly, with one row per spectrum and one column per measured channel. Freezing the backbone, however, leaves open which features should form its input. Wide tables remain challenging for TFMs~\citep{feuer2023scaling,kolberg2026wide}, and supplying every channel as a column can carry substantial computational cost. The construction of the input table is therefore a central design decision when a frozen TFM is applied to spectra.

Reducing the width of this table introduces a trade-off. Because neighbouring channels are correlated, a spectrum can often be summarized by far fewer variables, which lowers the cost of downstream prediction. Compression can also discard useful information, because a spectral direction with little overall variation may still be informative for a particular analyte or category. Moreover, the relevant directions may differ between targets measured on the same spectra. How closely a compact representation reproduces the original spectra is therefore an incomplete guide to its value, which must be assessed through predictive performance. Computational cost must likewise be assessed over the complete workflow, since a compact table may be inexpensive to process but costly to construct. A useful representation should thus preserve predictive information while keeping both its preparation and the subsequent prediction inexpensive.

Existing ways of constructing such a representation differ widely in complexity. At one end, contiguous binning averages adjacent channels, as in piecewise aggregate approximation~\citep{keogh2001paa}, and binning has been used to reduce the dimension of Raman spectra for classification~\citep{webbrobertson2012}. It is inexpensive and requires no fitting, but it groups channels by position alone, regardless of how they vary across spectra or relate to the response. At the other end, Raman-specific pipelines construct several complementary descriptions of each spectrum. RamanPFN combines global compositional unmixing (GCU), local vibrational subspace encoding (LVSE), and prediction aggregation~\citep{ramanpfnv3}. These components capture different aspects of spectral structure, but each adds preparation or integration steps before the final prediction is available. Between these extremes lies a single global linear projection, which adapts to the training data in one fitting step. This paper examines to what extent such a projection can provide a suitable input for a frozen TFM. Answering this question requires comparisons that hold the spectra, training and test partitions, and backbone fixed while the representation changes.

Principal component analysis (PCA) and partial least squares (PLS) are two established ways to construct such a projection, with different objectives~\citep{pca,pls}. PCA retains the directions of greatest spectral variance without using the responses, so one projection serves every target measured on the same spectra, but informative low-variance directions may be lost. PLS uses the covariance between training spectra and responses, which directs the representation towards the target but requires a separate, label-dependent fit for each one. Prior work with TabPFN lends support to response-guided compression, with PLS giving the strongest overall predictions in soil spectroscopy~\citep{barkov2026} and a supervised projection proposed for plant reflectance~\citep{osco2026mspa}. Which objective is preferable for Raman classification and quantification at matched feature widths remains open.

We present CompactRaman, which combines a single PCA or PLS projection with a frozen TabPFN predictor. The projection is fitted on the training partition and applied unchanged to the held-out spectra, and the resulting features form the input table of the backbone. We compare both variants with raw spectra, contiguous binning, a convolutional encoder, and RamanPFN on 63 classification and regression targets from 31 datasets. All methods use the same partitions and backbone, and the two projections, binning, and the encoder share a common feature width within each task.

At these widths, PCA achieves the highest average classification accuracy and the lowest average regression error, and requires less time on average than raw spectra in both tasks. Both variants also require less peak GPU memory than raw spectra on every evaluated target. PLS is more accurate than PCA for bacterial identification. These findings indicate that a single linear projection can provide an effective and computationally efficient input for a frozen TFM, and that the preferred projection depends on the target.

Our contributions are the following:

\begin{itemize}
\item We introduce CompactRaman, which pairs a single training-fitted PCA or PLS projection with a frozen TabPFN backbone for Raman classification and regression.
\item We compare CompactRaman with four alternative input workflows on 63 targets from 31 datasets under matched partitions and a common backbone, reporting predictive performance, computation time, and peak GPU memory.
\item We characterize how the choice between PCA and PLS and the feature width affect prediction across Raman targets.
\end{itemize}

All source code and resources are available at
\mbox{\url{https://github.com/chdavalas/compactraman}}.

\section{Related Work}

TFMs learn predictive behaviour during pretraining and use labelled observations as context at inference~\citep{tabpfn,tabpfn3,tabiclv2}. Applying them to tables with many features has motivated several strategies, which differ in the part of the prediction pipeline they modify. Sketching and feature selection reduce or restrict the input~\citep{feuer2023scaling}, whereas divide-and-conquer inference distributes the prediction problem across smaller inputs~\citep{ye2025closer}. Other approaches change the model itself, through compact tokenization of the features~\citep{habib2026gotabpfn} or continued pretraining on wide synthetic tables~\citep{kolberg2026wide}. CompactRaman reduces the input through a linear projection and leaves both the inference procedure and the backbone weights unchanged.

For spectral data, linear projections are a natural way to reduce the input, since PCA and PLS are established methods for summarizing correlated channels~\citep{pca,pls}. Barkov et al.~\citep{barkov2026} compare full spectra, PCA scores, and PLS latent variables as inputs to TabPFN for soil regression from visible--near-infrared and mid-infrared spectra. PLS gives the strongest overall predictions, although TabPFN also performs well on full spectra. Osco et al.~\citep{osco2026mspa} propose a supervised projection for plant reflectance that combines local spectral structure with global supervised features before prediction. Both studies show that the choice of representation matters when pretrained tabular predictors are applied to spectra. We examine this choice for Raman spectra, comparing PCA and PLS at matched widths in both classification and regression and measuring computational cost alongside predictive performance.

Representations designed for Raman spectra have instead focused on physical or local spectral structure. Georgiev et al.~\citep{georgiev2024} develop physics-constrained autoencoders that recover endmembers and their abundances from Raman mixtures, and compare them with PCA. Closest to our work, RamanPFN combines global mixture coordinates with local spectral features before prediction with a frozen TFM~\citep{ramanpfnv3}. Its authors report that only 4.4\% of sampled channel pairs co-occurred in a forward pass across the five widest tasks, although every channel was covered individually~\citep{ramanpfnv3}. A global projection offers a different route, since each feature combines all channels and a single table can represent the whole spectrum. CompactRaman evaluates whether this simpler construction provides an effective input for a frozen TFM.

\section{Methodology}\label{sec:methodology}
\begin{figure}[t]
\centering
\resizebox{\linewidth}{!}{%
\begin{tikzpicture}[>=Latex,line cap=round,line join=round,
 flow/.style={->,draw=ink!75,line width=.85pt},
 label/.style={align=center,font=\footnotesize,text=ink,inner sep=0pt},
 unit/.style={circle,draw=ink,line width=.7pt,fill=white,inner sep=0pt,minimum size=4pt}]
% Spectral graphics for the training and held-out partitions.
\foreach \yy in {1.15,-1.75} {
 \begin{scope}[shift={(0,\yy)}]
  \draw[ink!30,line width=.5pt] (0,0)--(0,.72) (0,0)--(1.8,0);
  \foreach \offset/\shade in {0/90,.17/65,.34/40} {
   \draw[ink!\shade,line width=.85pt] plot[domain=.04:1.75,samples=90]
    (\x,{.035+\offset+.27*exp(-((\x-.4)/.085)^2)
      +.19*exp(-((\x-.91)/.12)^2)+.32*exp(-((\x-1.43)/.07)^2)});
  }
 \end{scope}
}
\node[label] at (.9,.78) {Training spectra $\mathbf X_T$};
\node[label] at (.9,-2.14) {Held-out spectra $\mathbf X_Q$};
\foreach \xx/\cc in {.52/ink!30,.90/ink!60,1.28/ink}
 \fill[\cc] (\xx,-.12) circle (.075);
\node[label] at (.9,-.48) {Training responses $\mathbf y_T$};
% Two alternative training-fitted representations.
\path[draw=ink,fill=pale,line width=.85pt,rounded corners=3pt]
 (3.00,.80) rectangle (5.80,1.90);
\path[draw=ink,fill=pale,line width=.85pt,rounded corners=3pt]
 (3.00,-.55) rectangle (5.80,.55);
\foreach \yy/\cc in {1.35/ink,0/ink} {
 \begin{scope}[shift={(3.18,\yy-.35)}]
  \draw[ink!25,line width=.5pt] (0,0)--(0,.72) (0,0)--(.93,0);
  \draw[\cc,line width=1.1pt,->] (.07,.10)--(.85,.65);
  \foreach \xx/\vv in {.12/.19,.24/.16,.34/.34,.48/.31,.59/.48,.69/.47,.77/.64}
   \fill[\cc] (\xx,\vv) circle (.033);
 \end{scope}
}
\node[label,font=\footnotesize\bfseries] at (4.95,1.60) {PCA};
\node[label,font=\scriptsize] at (4.95,1.15) {Fit on $\mathbf X_T$};
\node[label,font=\footnotesize\bfseries] at (4.95,.25) {PLS};
\node[label,font=\scriptsize] at (4.95,-.20) {Fit on $\mathbf X_T,\mathbf y_T$};
\node[label,font=\scriptsize] at (4.4,.675) {or};
\node[label] at (4.4,2.19) {Feature width $d$};
\draw[flow] (1.96,1.45)--(3.00,1.45);
\draw[flow] (2.43,1.45)--(2.43,.17)--(3.00,.17);
\draw[flow] (1.96,-.12)--(3.00,-.12);
\draw[flow] (5.80,1.35)--(6.10,1.35)--(6.50,.70);
\draw[flow] (5.80,0)--(6.10,0)--(6.50,.70);
\draw[flow] (6.50,.70)--(7.10,.70);
% Reuse the selected fitted parameters for held-out spectra.
\draw[flow,draw=ink!55] (6.50,.70)--(6.50,-.76)--(4.40,-.76)--(4.40,-1.13);
\path[draw=ink!65,fill=pale,line width=.8pt]
 (3.00,-1.13)--(5.80,-1.43)--(5.80,-1.87)--(3.00,-2.17)--cycle;
\foreach \delta/\cc in {-.32/ink!70,0/ink!70,.32/ink!70}
 \draw[\cc,line width=.9pt] (3.18,-1.65+\delta)--(5.60,-1.65+.35*\delta);
\node[label] at (4.40,-2.45) {Apply fitted projection};
\node[label,font=\scriptsize] at (4.40,-2.80)
 {$\boldsymbol\mu,\mathbf W_d$};
\draw[flow] (1.96,-1.65)--(3.00,-1.65);
\draw[flow] (5.80,-1.65)--(7.10,-1.65);
% Narrow feature tables: training responses stay with the context only.
\foreach \row in {0,...,3} {
 \foreach \col in {0,...,3} {
  \pgfmathsetmacro{\shade}{16+mod(\row*3+\col*2,5)*11}
  \fill[ink!\shade] (7.28+.25*\col,1.22-.25*\row) rectangle ++(.21,-.21);
 }
}
\foreach \row/\cc in {0/ink!30,1/ink!60,2/ink,3/ink!30}
 \fill[\cc] (8.55,1.115-.25*\row) circle (.073);
\node[label] at (7.90,-.24) {Projected context\\$\mathbf Z_T,\mathbf y_T$};
\foreach \row in {0,1} {
 \foreach \col in {0,...,3} {
  \pgfmathsetmacro{\shade}{16+mod(\row*2+\col*3,5)*11}
  \fill[ink!\shade] (7.28+.25*\col,-1.40-.25*\row) rectangle ++(.21,-.21);
 }
}
\node[label] at (7.90,-2.39) {Projected queries\\$\mathbf Z_Q$};
% Frozen predictor: a labelled neural-network graphic.
\path[draw=ink,line width=.85pt,fill=pale]
 (9.70,-.47)--(9.92,-.69)--(11.78,-.69)--(12.00,-.47)
 --(12.00,.57)--(11.78,.79)--(9.92,.79)--(9.70,.57)--cycle;
\foreach \aa in {-.33,.05,.43} {
 \foreach \bb in {-.42,-.10,.22,.54}
  \draw[ink!25,line width=.6pt] (10.08,\aa)--(10.85,\bb);
}
\foreach \aa in {-.42,-.10,.22,.54} {
 \foreach \bb in {-.22,.32}
  \draw[ink!25,line width=.6pt] (10.85,\aa)--(11.62,\bb);
}
\foreach \yy in {-.33,.05,.43} \node[unit] at (10.08,\yy) {};
\foreach \yy in {-.42,-.10,.22,.54} \node[unit,fill=ink!20] at (10.85,\yy) {};
\foreach \yy in {-.22,.32} \node[unit,fill=ink!45] at (11.62,\yy) {};
\node[label,font=\footnotesize\bfseries] at (10.85,-1.02) {Frozen TFM};
\node[label] at (10.85,-1.41) {$f_\theta(\mathbf Z_T,\mathbf y_T,\mathbf Z_Q)$};
\draw[flow] (8.87,.70)--(9.70,.35);
\draw[flow] (8.50,-1.65)--(9.70,-.28);
% Labelled prediction graphics for categorical and continuous outputs.
\draw[flow] (12.15,.05)--(12.57,.05)--(12.92,.65);
\draw[flow] (12.57,.05)--(12.92,-.85);
\draw[ink!35,line width=.5pt] (13.13,.23)--(13.13,1.18) (13.13,.23)--(14.68,.23);
\fill[ink!30] (13.32,.24) rectangle (13.56,.52);
\fill[ink!85] (13.78,.24) rectangle (14.02,1.07);
\fill[ink!30] (14.24,.24) rectangle (14.48,.41);
\draw[ink!35,line width=.5pt] (13.13,-1.31)--(13.13,-.36) (13.13,-1.31)--(14.68,-1.31);
\draw[ink!45,line width=.8pt] (13.29,-1.16)--(14.51,-.47);
\foreach \xx/\yy in {13.34/-1.13,13.55/-1.05,13.77/-.85,14.01/-.82,14.23/-.59,14.46/-.52}
 \fill[ink] (\xx,\yy) circle (.042);
\node[label] at (13.90,-1.91) {Predicted responses\\$\widehat{\mathbf y}_Q$};
\end{tikzpicture}%
}
\caption{Overview of CompactRaman. PCA is fitted on the training spectra $\mathbf X_T$, and PLS on both $\mathbf X_T$ and the training responses $\mathbf y_T$. The fitted mean $\boldsymbol\mu$ and projection matrix $\mathbf W_d$ transform the training and held-out spectra into $\mathbf Z_T$ and $\mathbf Z_Q$. The frozen TFM then predicts the held-out responses $\widehat{\mathbf y}_Q$ from $\mathbf Z_T$, $\mathbf y_T$, and $\mathbf Z_Q$.}
\label{fig:compactraman-pipeline}
\end{figure}
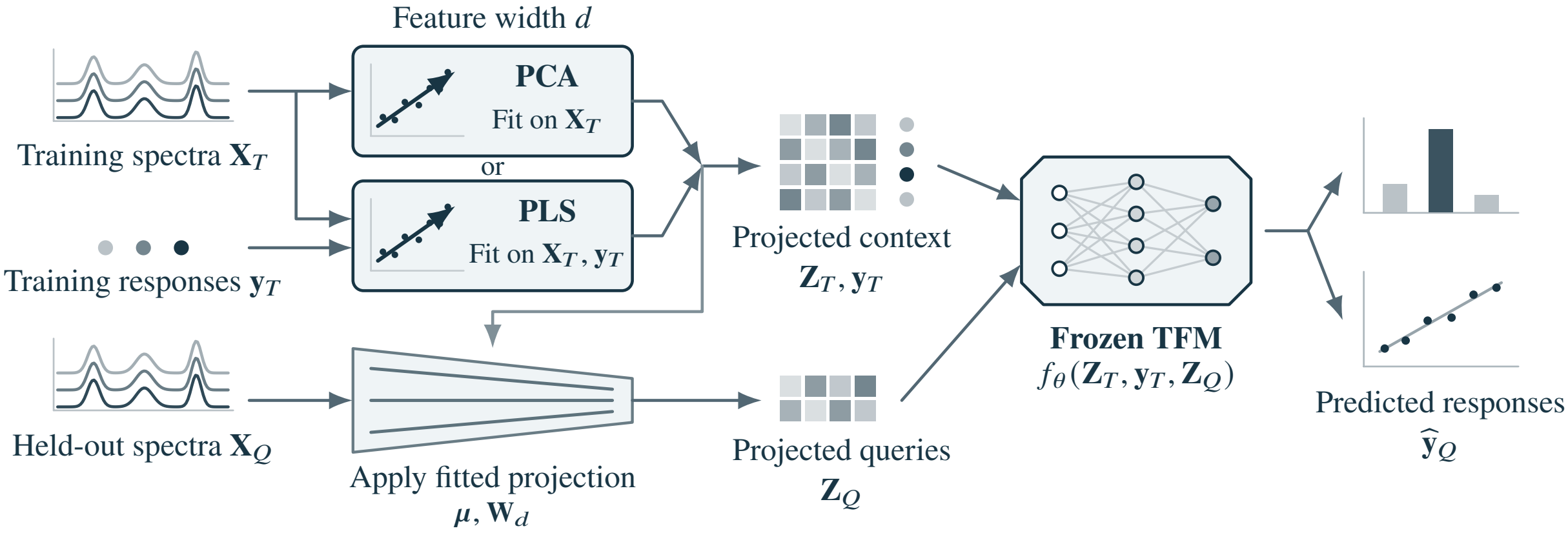

CompactRaman predicts from Raman spectra in two stages. It first fits a linear projection, using either PCA or PLS, that maps each spectrum to a small number of features. It then supplies the projected training and held-out spectra to a frozen TFM, which predicts the held-out responses. Figure~\ref{fig:compactraman-pipeline} summarizes the data flow.

% Keep the figure off the page on which the section starts.
\suppressfloats[t]

\subsection{Problem Formulation}
Let $\mathbf X_T\in\mathbb R^{n_T\times D}$ contain the training spectra, $\mathbf y_T$ their responses, and $\mathbf X_Q\in\mathbb R^{n_Q\times D}$ the held-out spectra. Each row is one spectrum and each column is one measured channel. The responses are real-valued scalars in regression and one of $C$ categories in classification. The task is to predict the responses $\mathbf y_Q$ of the held-out spectra from the labelled training spectra. Each regression target is treated as a separate prediction problem, including targets that share the same spectra.

CompactRaman seeks a map $\phi_T:\mathbb R^D\rightarrow\mathbb R^d$, with $d\ll D$, that reduces each spectrum to $d$ features. The map is fitted on the training partition only and applied unchanged to both partitions, giving the feature tables $\mathbf Z_T\in\mathbb R^{n_T\times d}$ and $\mathbf Z_Q\in\mathbb R^{n_Q\times d}$. Each column therefore represents the same feature in both tables, and no information from the held-out partition is used to fit the map.

\subsection{Linear Representations}
We consider two variants, CompactRaman--PCA and CompactRaman--PLS, named after the projection they use. Both apply a linear map to the centred spectra,
\begin{align}\label{eq:projection}
 \mathbf Z_S=(\mathbf X_S-\mathbf 1_S\boldsymbol\mu^{\mathsf T})\,\mathbf W_d,
 \qquad S\in\{T,Q\},
\end{align}
where $\boldsymbol\mu\in\mathbb R^D$ is the mean training spectrum, $\mathbf 1_S$ is a vector of $n_S$ ones, and $\mathbf W_d\in\mathbb R^{D\times d}$ is the projection matrix. The channels are centred but not scaled. The variants differ in how they estimate $\mathbf W_d$ from the centred training spectra $\bar{\mathbf X}_T=\mathbf X_T-\mathbf 1_T\boldsymbol\mu^{\mathsf T}$.

PCA selects the orthonormal directions that retain the most spectral variance~\citep{pca},
\begin{equation}\label{eq:pca}
 \mathbf W_d^{\mathrm{PCA}}=\operatorname*{arg\,max}_{\mathbf W^{\mathsf T}\mathbf W=\mathbf I_d}
 \bigl\lVert\bar{\mathbf X}_T\mathbf W\bigr\rVert_F^2 .
\end{equation}
The solution is given by the leading $d$ right singular vectors of $\bar{\mathbf X}_T$ and does not depend on the responses. The resulting scores are used without whitening.

PLS instead selects directions whose scores covary with the responses~\citep{pls}. Let $\bar{\mathbf Y}_T$ denote the centred responses, with one column for regression and one-hot encoded categories for classification. The components are estimated successively, with the $k$th weight vector given by
\begin{equation}\label{eq:pls}
 \mathbf w_k=\operatorname*{arg\,max}_{\lVert\mathbf w\rVert_2=1}
 \bigl\lVert\bar{\mathbf Y}_T^{\mathsf T}\bar{\mathbf X}_T^{(k)}\mathbf w\bigr\rVert_2 ,
 \qquad k=1,\ldots,d,
\end{equation}
where $\bar{\mathbf X}_T^{(1)}=\bar{\mathbf X}_T$ and $\bar{\mathbf X}_T^{(k)}$ is obtained by removing the contribution of the preceding $k-1$ components. The weight vectors are then expressed in terms of the original channels to form $\mathbf W_d^{\mathrm{PLS}}$, so that the projection in Eq.~\eqref{eq:projection} applies directly to held-out spectra. Because Eq.~\eqref{eq:pls} depends on the responses, PLS requires a separate projection for each target, whereas a PCA projection can be shared by all targets measured on the same spectra.

\subsection{Frozen-TFM Prediction}
The projected training spectra and their responses form the context of a pretrained TFM $f_\theta$, and the projected held-out spectra are its queries,
\begin{equation}\label{eq:prediction}
 \widehat{\mathbf y}_Q=f_\theta(\mathbf Z_T,\mathbf y_T,\mathbf Z_Q).
\end{equation}
The weights $\theta$ remain fixed, so the projection is the only component estimated for a new dataset. Both variants present the same interface to the backbone and differ only in the features they supply. In the PLS variant, the responses are used twice, first to estimate the projection and then to label the context.

Although the projection is linear, the complete predictor is not, because the TFM determines the relation between the projected features and the response. This also distinguishes CompactRaman--PLS from standard PLS regression, which predicts the response as a linear function of the same scores.

\FloatBarrier
\section{Experiments}\label{sec:experimental}
The experiments examine whether a compact linear projection preserves predictive performance, how much time and GPU memory it saves, how the results depend on the feature width, and whether they carry over to a second backbone.

\subsection{Evaluation Protocol}\label{sec:protocol}

Table~\ref{tab:conference-sources} summarizes the classification and regression datasets, which are taken from RamanBench~\citep{ramanbench2026}. We include every dataset for which all methods completed all targets and splits at the common feature widths, giving 63 targets from 31 datasets. We examined fourteen further datasets but excluded them. For ten of these, TabPFN-3 automatically used more than eight estimators on the raw spectra, so these runs did not match the setting of the other methods. Two had too few training spectra for PCA and PLS at the common widths, and two exceeded the number of classes supported in our evaluation. The comparison uses its own matched splits and does not constitute a complete RamanBench evaluation.

\begin{table}[!t]
\centering\small
\renewcommand{\arraystretch}{1.08}
\setlength{\tabcolsep}{3.5pt}
\caption{Datasets in the main comparison. Each listed target has complete results for all six methods. ``Sets'' gives the number of datasets in each row. Closely related datasets share a row, with values separated by slashes in the order named. Indented rows cover the seven instrument configurations of the bioprocess analyte data. Spectrum and channel counts refer to the loaded matrices before splitting.}\label{tab:conference-sources}
\begin{tabularx}{\linewidth}{@{}>{\raggedright\arraybackslash}Xrrrl@{}}
\toprule
Dataset or group & Sets & Spectra & Channels & Targets per set \\
\midrule
\multicolumn{5}{@{}l}{\textit{Classification (8 datasets)}} \\
Bacteria~\citep{data_ho_2019} & 1 & 78,500 & 1,000 & 1 (30 classes) \\
Alzheimer's disease (saliva)~\citep{data_bertazioli_2024} & 1 & 1,151 & 885 & 1 (2 classes) \\
ComFilE stroke~\citep{data_xue_2025} & 1 & 4,020 & 724 & 1 (2 classes) \\
COVID-19 (saliva)~\citep{data_bertazioli_2024} & 1 & 2,501 & 885 & 1 (3 classes) \\
Hair dyes (SERS)~\citep{data_higgins_2023} & 1 & 1,713 & 1,340 & 1 (4 classes) \\
Locust phase (hemolymph)~\citep{data_holman_2026} & 1 & 5,000 & 855 & 1 (2 classes) \\
Alzheimer's disease (serum)~\citep{data_xue_2025} & 1 & 3,417 & 724 & 1 (3 classes) \\
Prostate cancer (serum)~\citep{data_bi2024sersomes} & 1 & 12,601 & 725 & 1 (3 classes) \\
\midrule
\multicolumn{5}{@{}l}{\textit{Regression (23 datasets)}} \\
Bioprocess substrates (phosphate, sulfate)~\citep{data_lange_2026} & 1 & 6,960 & 1,870 & 2 \\
Sugars (low-SNR / high-SNR)~\citep{georgiev2024} & 2 & 7,840 / 1,960 & 2,000 & 4 (sugars) \\
Adenine (colloidal gold / solid gold)~\citep{data_fornasaro_2020} & 2 & 225 / 810 & 534 & 1 \\
Amino acids (glycine, leucine, phenylalanine, tryptophan)~\citep{data_rini_2020} & 4 & 90 each & 1,024 & 1 \\
Bioprocess analytes~\citep{lange2025} & & & & \\
\quad Anton (532 nm / 785 nm) & 2 & 270 each & 1,601 / 1,001 & 3 \\
\quad Metrohm / Mettler Toledo & 2 & 399 / 275 & 1,875 / 2,901 & 3 \\
\quad tec5 / Tornado & 2 & 395 / 385 & 2,911 / 3,001 & 3 \\
\quad Timegate & 1 & 133 & 486 & 3 \\
ChEMBL molecules~\citep{data_liang2025dataset} & 1 & 140,785 & 1,901 & 6 \\
\textit{E.\ coli} fermentation~\citep{data_lange_2025_bit} & 1 & 379 & 1,870 & 1 \\
\textit{E.\ coli} metabolites~\citep{data_lange_2025_bit} & 1 & 1,920 & 594 & 2 \\
\textit{E.\ coli} metabolites (Dig4Bio)~\citep{data_lange_2025_bit} & 1 & 384 & 1,869 & 3 \\
Fuel (benchtop / handheld)~\citep{data_voigt_2019,data_legner_2019_ef} & 2 & 179 each & 961 / 1,901 & 1 \\
High-throughput biocatalysis (AXP)~\citep{data_lange_2025_bit} & 1 & 344 & 2,048 & 4 \\
\bottomrule
\end{tabularx}
\end{table}

For each dataset, we repeat a random 80/20 split at the spectrum level three times. All methods use the same training and test partitions within each repeat, and every representation is fitted on the training partition only. The same spectrum may appear in the test sets of different repeats.

All compressed representations use a common width of 96 features for classification and 48 for regression. We refer to these as the \emph{common widths} and use them for the main comparison. The sensitivity analysis additionally evaluates the grid $\{8,24,48,96,184,368\}$, subject to the rank of the training data. PCA uses randomized singular value decomposition with seven power iterations, and PLS uses at most 500 iterations with a tolerance of $10^{-6}$.

TabPFN-3 is the backbone in all comparisons except the backbone ablation. Every method uses eight estimators in total, which RamanPFN-v3 divides equally among its four views. The seven classification datasets with two to four classes use its native classifier. For the 30-class bacterial identification task, all methods use an error-correcting output-code (ECOC) wrapper with four submodels~\citep{tabpfnextensions042}, each of which receives the full training partition. This gives 32 estimators per method. The cost of this adaptation is included in the reported measurements.

We report accuracy and macro-F1 for classification, and root mean squared error (RMSE) and mean absolute error (MAE) for regression, with accuracy and RMSE as the primary metrics. Total time covers representation preparation, model fitting, and prediction, whereas downstream time covers only the last two. GPU memory is the peak allocation. Results are means over the three splits, with sample standard deviations where shown. Counts of targets with better mean scores are descriptive and do not imply statistical significance, since targets and repeats may share spectra or sources.

\subsection{Baselines}
We compare the two CompactRaman variants with four baselines that use the same backbone.

\emph{Raw spectra} supplies all measured channels to the backbone without compression.

\emph{Contiguous binning} divides the $D$ channels into $d$ contiguous bins of approximately equal size, with edges $e_k=\lfloor kD/d\rfloor$ for $k=0,\ldots,d$, and uses the mean intensity of each bin as a feature. It has no fitted parameters.

\emph{CNN pseudo-Voigt} trains a convolutional encoder to reconstruct normalized training spectra without using the responses. Its decoder sums a constant baseline and pseudo-Voigt peaks~\citep{thompson1987}, each mixing Gaussian and Lorentzian profiles. The encoder predicts an amplitude, a centre, and two widths for each of $K$ peak slots. The retained peaks are ordered by centre and unused slots are filled with zeros, giving $d=4K$ features.

\emph{RamanPFN-v3} is our reconstruction of the published pipeline with TabPFN-3~\citep{ramanpfnv3}. It joins shared LVSE features with four GCU unmixings at nominal ranks 16 and 32 and averages the four resulting predictions uniformly. For the bacteria, bioprocess substrate, and sugar datasets, each joint table has 205 or 221 columns, with 852 columns in total.

Standalone principal-component regression, PLS regression, and PLS discriminant analysis are not included, so the results concern PCA and PLS as inputs to a TFM.

\subsection{Predictive Results}\label{sec:main-results}
Table~\ref{tab:journal-v3-fixed-summary} reports the main comparison at the common widths. CompactRaman--PCA achieves the highest average classification accuracy and the lowest average regression error. Compared with raw spectra, it improves accuracy on six of the eight classification targets and ties on the other two, and it lowers RMSE on 38 of the 55 regression targets. Compared with RamanPFN-v3, it improves accuracy on five classification targets, ties on two, and lowers RMSE on 29 regression targets. The average gain in regression therefore reflects larger improvements on some targets rather than a consistent advantage. For example, PCA has lower error than both raw spectra and RamanPFN-v3 for phosphate and sulfate, whereas RamanPFN-v3 is better for low-SNR fructose and high-SNR sucrose. Among the remaining baselines, contiguous binning is close to PCA in classification but has higher average error in regression.

\begin{table}[!t]
\centering\small\setlength{\tabcolsep}{3.5pt}
\caption{Predictive performance and computational cost at the common feature widths, averaged over the datasets in Table~\ref{tab:conference-sources}. The four compression methods use 96 features for classification and 48 for regression. For each target, we average scores and costs across three matched splits and divide the mean RMSE by that of raw spectra. We then average targets within datasets and weight datasets equally, using arithmetic means for accuracy and geometric means for the other columns. GPU is the peak allocated memory. Bold marks the best value in each column at the displayed precision, including ties.}\label{tab:journal-v3-fixed-summary}
\begin{tabular}{@{}lrrrrrr@{}}
\toprule
 & \multicolumn{3}{c}{Classification} & \multicolumn{3}{c@{}}{Regression} \\
\cmidrule(lr){2-4}\cmidrule(l){5-7}
Method & \shortstack[r]{Accuracy\\(\%) $\uparrow$} & \shortstack[r]{Time\\(s) $\downarrow$} & \shortstack[r]{GPU\\(GiB) $\downarrow$} & \shortstack[r]{RMSE\\/ raw $\downarrow$} & \shortstack[r]{Time\\(s) $\downarrow$} & \shortstack[r]{GPU\\(GiB) $\downarrow$} \\
\midrule
\textbf{CompactRaman--PCA (Ours)} & \best{99.13} & 6.72 & \best{1.16} & \best{0.804} & 4.95 & \best{0.46} \\
\textbf{CompactRaman--PLS (Ours)} & 97.10 & 16.86 & \best{1.16} & 1.499 & 7.74 & \best{0.46} \\
Raw spectra & 97.39 & 9.79 & 2.01 & 1.000 & 6.67 & 1.08 \\
RamanPFN-v3~\citep{ramanpfnv3} & 98.68 & 33.19 & 2.00 & 0.850 & 16.26 & 0.75 \\
Contiguous binning & 99.01 & \best{6.53} & \best{1.16} & 1.016 & \best{4.64} & \best{0.46} \\
CNN pseudo-Voigt & 95.95 & 52.34 & 1.17 & 1.676 & 11.06 & \best{0.46} \\
\bottomrule
\end{tabular}
\end{table}

The two projections behave differently. CompactRaman--PLS is the most accurate method for bacterial identification, but its average accuracy is slightly below that of raw spectra, and its average regression error is higher. At 48 features, PLS has lower RMSE than PCA on only 10 of the 55 regression targets. Section~\ref{sec:analysis} shows that this result depends strongly on the feature width.

\subsection{Computational Cost}\label{sec:cost}
Both CompactRaman variants reduce peak GPU memory relative to raw spectra on all 63 targets. The average reduction is 42\% for classification and 57\% for regression. The saving comes from the smaller input table, and the other compressed inputs of the same width achieve similar reductions. PCA also uses less GPU memory than RamanPFN-v3 on every target.

The variants differ in time. PCA reduces the average total time relative to raw spectra by 31\% for classification and 26\% for regression, and is faster on 61 of the 63 targets. It is also faster than RamanPFN-v3 on every target, with a median speedup of 2.86 for regression. Contiguous binning is slightly faster still, since it requires no fitting. PLS takes longer than raw spectra on average because fitting the projection outweighs the time saved in prediction.

\subsection{Sensitivity Analysis of Feature Width}\label{sec:analysis}
\begin{figure}[!t]
\centering
\includegraphics[width=\linewidth]{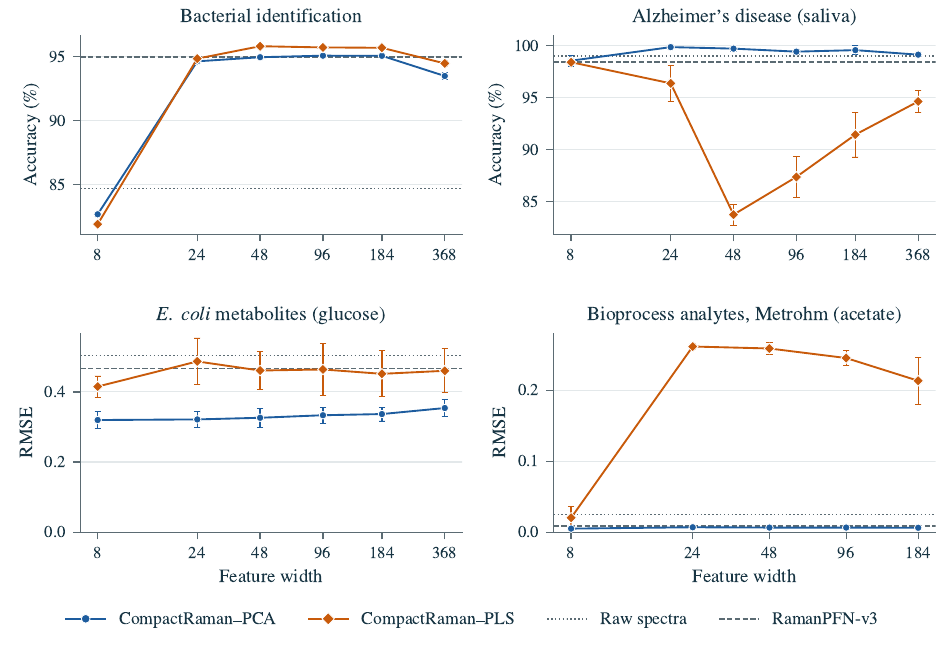}
\caption{Effect of the feature width on four targets, selected to illustrate different responses to compression. Points and error bars show the mean and sample SD across the three matched splits. Horizontal lines give the mean scores of raw spectra and RamanPFN-v3. The common widths are 96 for classification and 48 for regression.}
\label{fig:compactraman-width}
\end{figure}

Table~\ref{tab:width-summary} compares the two variants across feature widths, and Figure~\ref{fig:compactraman-width} shows four targets with different responses to compression. PCA is stable once the representation is wide enough. Its average scores change little from 24 features upwards, whereas eight features are often too few. PLS behaves differently. At eight features it has lower RMSE than PCA on 30 of the 55 regression targets, although its average error remains higher. At 24 and 48 features, its average error increases sharply and it is better on only 10 targets.

\begin{table}[!t]
\centering\small\setlength{\tabcolsep}{5pt}
\caption{Effect of feature width on the two CompactRaman variants. Averages follow Table~\ref{tab:journal-v3-fixed-summary}. ``PLS better'' counts the targets on which PLS has the better mean score. Regression at width 96 is omitted because this width is not available for every dataset. Bold marks the better variant.}\label{tab:width-summary}
\begin{tabular}{@{}rrrrrrr@{}}
\toprule
 & \multicolumn{3}{c}{Classification, accuracy (\%) $\uparrow$} & \multicolumn{3}{c@{}}{Regression, RMSE / raw $\downarrow$} \\
\cmidrule(lr){2-4}\cmidrule(l){5-7}
Width & PCA & PLS & PLS better & PCA & PLS & PLS better \\
\midrule
8 & 95.59 & \best{96.19} & 2 of 8 & \best{0.901} & 1.038 & 30 of 55 \\
24 & \best{99.15} & 98.36 & 1 of 8 & \best{0.799} & 1.650 & 10 of 55 \\
48 & \best{99.17} & 96.69 & 2 of 8 & \best{0.804} & 1.499 & 10 of 55 \\
96 & \best{99.13} & 97.10 & 1 of 8 & -- & -- & -- \\
\bottomrule
\end{tabular}
\end{table}

The deterioration of PLS is uneven across datasets. In the saliva dataset for Alzheimer's disease, its accuracy falls from 98.41\% at eight features to 83.77\% at 48, while PCA reaches 99.71\%. In three bioprocess datasets (Anton 785~nm, Metrohm, and Tornado), the average RMSE of PLS at 48 features is 9 to 11 times that of raw spectra. These large ratios occur where raw spectra already predict the targets almost perfectly, so that even moderate absolute errors weigh heavily. PLS remains competitive elsewhere. It is more accurate than PCA for bacterial identification at every width from 24 features, and at 48 features it has lower RMSE for both fuel datasets and for four of the six ChEMBL targets.

A possible explanation is overfitting of the supervised projection. PLS uses the training responses to construct the features that later form the labelled context. When many components are fitted, these features can appear more predictive in the training partition than they are for held-out spectra, and the frozen backbone has no means of detecting the difference. PCA avoids this effect because it does not use the responses. The number of training spectra alone does not account for the differences between datasets, since PLS shows no comparable deterioration on several of the smallest ones. It also fails on Anton 785~nm at eight features. We have not tested the explanation directly, and computing the training features by cross-fitting would provide such a test.

\begin{figure}[!t]
\centering
\includegraphics[width=\linewidth]{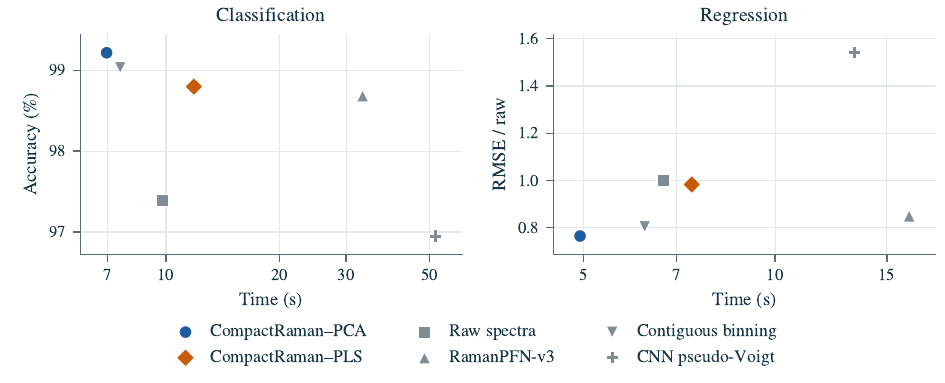}
\caption{Predictive performance versus time at dataset-specific widths selected from the reported test scores. The classification cohort contains eight datasets, and the regression cohort contains 23 datasets with 55 targets. Each point summarizes one method with equal weight per dataset. Time is a geometric mean, shown on a logarithmic scale. RMSE/raw below 1 indicates lower error than raw-spectrum TabPFN-3.}
\label{fig:compactraman-cost}
\medskip
\includegraphics[width=\linewidth]{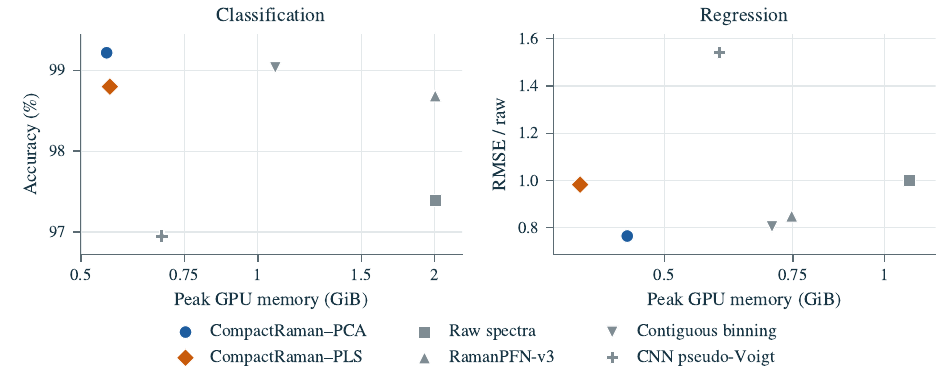}
\caption{Predictive performance versus peak GPU memory at the same retrospectively selected widths as Figure~\ref{fig:compactraman-cost}. Memory is the peak allocation, averaged over the three splits and then by geometric means within and across datasets, and is shown on a logarithmic scale. RMSE/raw uses raw-spectrum TabPFN-3 as the reference for each target.}
\label{fig:compactraman-gpu}
\end{figure}

Figures~\ref{fig:compactraman-cost} and~\ref{fig:compactraman-gpu} complement the common-width comparison with the best width observed for each method and dataset. Because these widths are selected using the reported test scores, the results are exploratory and indicate what each method can reach rather than its expected performance. In this setting, PCA has the highest average accuracy, the lowest average regression error, and the lowest average time in both tasks. PLS improves considerably over the common widths and slightly outperforms raw spectra in regression, which again indicates that its width requires careful selection.

\subsection{Backbone Ablation}
\label{app:backbone-ablation}
To examine whether the results depend on the backbone, we replace TabPFN-3 with TabICLv2~\citep{tabiclv2} for both variants on all 63 targets, using the same splits and common widths. Table~\ref{tab:backbone-ablation} summarizes the comparison.

\begin{table}[!t]
\centering\small\setlength{\tabcolsep}{3pt}
\caption{Predictive performance and resource use in the backbone ablation.
We average across the three splits for each target, then aggregate targets
within datasets and weight datasets equally. Accuracy uses arithmetic
means. RMSE ratios, times, and mean GPU peaks use geometric means.
Each RMSE ratio uses the TabPFN-3 mean RMSE for the same target and projection.
Total time includes representation preparation, fitting, and prediction.
GPU memory is measured as peak PyTorch allocation. The last column gives
the highest peak across individual splits and the dataset where it occurred.
Bold marks the better backbone within each projection and task.}
\label{tab:backbone-ablation}
\begin{tabular}{@{}L{19mm}L{19mm}rrrrl@{}}
\toprule
Projection & Backbone & Score
  & \shortstack{Time\\(s)}
  & \shortstack{Fit and predict\\(s)}
  & \shortstack[r]{Geometric mean\\GPU peak (GiB)}
  & \shortstack[l]{Maximum GPU peak\\(GiB), dataset} \\
\midrule
\multicolumn{7}{@{}l}{\emph{Classification (8 targets), accuracy (\%) $\uparrow$}} \\
PCA & TabPFN-3 & 99.125 & 6.72 & 6.03 & \best{1.16} & \best{2.40}, Bacteria \\
                      & TabICLv2 & \best{99.129} & \best{5.08} & \best{2.76} & 1.78 & 28.16, Bacteria \\
PLS  & TabPFN-3 & \best{97.098} & 16.86 & 10.07 & \best{1.16} & \best{2.40}, Bacteria \\
                      & TabICLv2 & 97.016 & \best{11.79} & \best{3.38} & 1.78 & 28.16, Bacteria \\
\midrule
\multicolumn{7}{@{}l}{\emph{Regression (55 targets), RMSE relative to matched TabPFN-3 $\downarrow$}} \\
PCA & TabPFN-3 & 1.000 & 4.95 & 4.60 & 0.46 & \best{3.69}, ChEMBL molecules \\
                      & TabICLv2 & \best{0.938} & \best{1.20} & \best{0.65} & \best{0.34} & 22.60, ChEMBL molecules \\
PLS  & TabPFN-3 & 1.000 & 7.74 & 6.24 & 0.46 & \best{3.69}, ChEMBL molecules \\
                      & TabICLv2 & \best{0.956} & \best{2.08} & \best{0.98} & \best{0.34} & 22.60, ChEMBL molecules \\
\bottomrule
\end{tabular}
\end{table}

Classification accuracy changes little between backbones. In regression, TabICLv2 reduces the average RMSE with both projections, with lower mean error on 28 of 55 targets for PCA and 29 of 55 for PLS. It is also faster in both tasks, mostly because of shorter fitting and prediction. On ChEMBL and bacterial identification, the two datasets with the largest allocations, it finishes faster with PCA but requires substantially more GPU memory. Establishing how memory scales with context size and feature width would require varying these factors systematically.

\subsection{Discussion}\label{sec:predictive-gains}
\begin{figure}[!t]
\centering
\includegraphics[width=\linewidth]{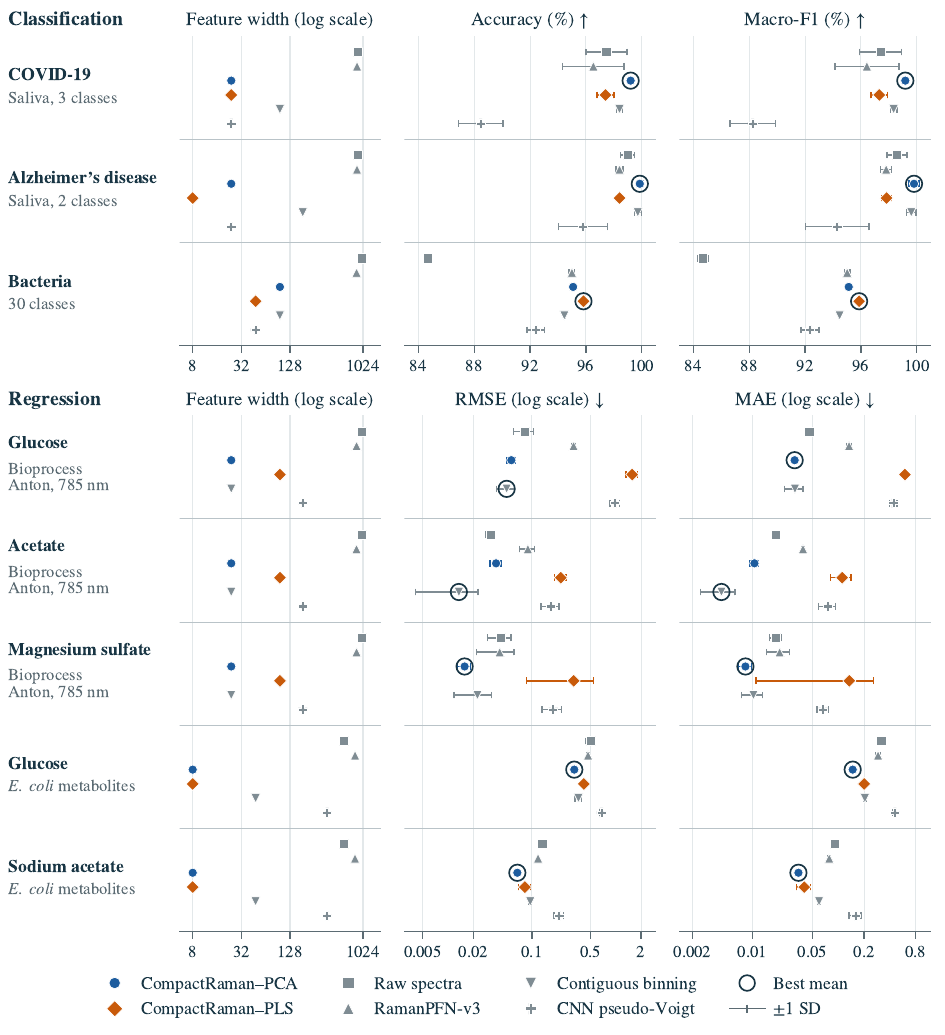}
\caption{Performance at the best observed widths for the datasets with the largest gains over RamanPFN-v3. Markers show means and error bars show one sample SD in each direction across three matched splits. Rings mark the best unrounded mean for each target and metric. Feature width, RMSE, and MAE are shown on logarithmic scales. The width of RamanPFN-v3 is the sum of the feature counts of its four views.}
\label{fig:largest-gains}
\end{figure}

Figure~\ref{fig:largest-gains} shows where the gains are largest. It includes the three classification and two regression datasets with the greatest improvement over RamanPFN-v3, using the better CompactRaman variant at its best observed width. PCA with 24 features improves accuracy by 2.67 percentage points for COVID-19 saliva and by 1.45 points for Alzheimer's disease saliva, and PLS with 48 features improves bacterial identification by 0.83 points. In regression, PCA reduces RMSE by 67.33\% on average across the three Anton 785~nm analytes and by 37.48\% for the \textit{E. coli} metabolites. Contiguous binning is nevertheless better than PCA for glucose and acetate on Anton 785~nm.

These datasets were chosen for their gains and are not representative of all targets. At the common widths, PCA has higher RMSE than raw spectra on 17 of the 55 regression targets, including both fuel datasets and five of the six ChEMBL targets. In these cases, 48 components may omit information that remains available in the full spectrum. Compression is therefore not uniformly beneficial, even when it improves the average.

Overall, the results support PCA as the default projection. It requires no responses, gives stable average scores from 24 features upwards, and reduces both time and memory on average. PLS can be preferable for individual targets, such as bacterial identification, but its width needs to be validated on training data.

The projection is not tied to a particular backbone, since it only changes the input table. We used the same projections with TabPFN-3 and TabICLv2, and the choice between the two is mainly practical. TabICLv2 is faster and has lower average regression error, whereas TabPFN-3 requires far less GPU memory on the largest datasets. The baselines were evaluated only with TabPFN-3, so whether the advantage of PCA over them extends to other TFMs remains to be tested.

Two limitations affect the interpretation of these results. The splits are made at the spectrum level, so spectra from the same specimen or acquisition batch may appear in both partitions, and performance on new specimens may be lower. In addition, the common widths were examined retrospectively, and an independent evaluation would be needed to confirm them.

\FloatBarrier

\section{Conclusions}
We examined whether a single linear projection can provide a suitable input for a frozen TFM in Raman prediction. CompactRaman fits a PCA or PLS projection on the training spectra and passes the resulting features to a pretrained backbone. Across a diverse collection of classification and regression datasets, PCA achieved the highest average accuracy and the lowest average regression error among the compared methods, while also reducing average computation time relative to raw spectra. Both projections lowered peak GPU memory on every target. These results show that a simple and inexpensive representation can be sufficient for effective prediction, although compression did not improve every target.

The two projections suit different conditions. PCA is the safer default because it does not depend on the responses and its average performance is stable once enough components are retained. PLS was the most accurate method for bacterial identification, but its performance deteriorated on several datasets as the number of components increased. In this study, the backbone remained frozen and only its input changed. In future work, we plan to move towards adapting the tabular model itself, for example through fine-tuning or continued pretraining on spectral data, so that it can better exploit the structure of Raman spectra.

\section*{Acknowledgements}
This work has received funding from the European Union's Horizon Innovation Actions under Grant Agreement no.~101168416 (ARMADILLO).

\FloatBarrier
\begingroup\fontsize{8.5}{9.5}\selectfont
\setlength{\bibsep}{0pt}
\titlespacing*{\section}{0pt}{1ex}{.5ex}
\renewcommand{\refname}{References}
\newcommand{\doi}[1]{doi: \href{https://doi.org/#1}{\urlstyle{same}\nolinkurl{#1}}}
\bibliographystyle{unsrtnat-doi}
\bibliography{references}

@article{tabpfn,
 author={Hollmann, Noah and M\"uller, Samuel and Purucker, Lennart and Krishnakumar, Arjun and K\"orfer, Max and Hoo, Shi Bin and Schirrmeister, Robin Tibor and Hutter, Frank},
 title={Accurate predictions on small data with a tabular foundation model},
 journal={Nature}, volume={637}, pages={319--326}, year={2025},
 doi={10.1038/s41586-024-08328-6},
 url={https://www.nature.com/articles/s41586-024-08328-6}
}

@misc{tabiclv2,
 author={Qu, Jingang and Holzm\"uller, David and Varoquaux, Ga\"el and Le Morvan, Marine},
 title={{TabICLv2}: A better, faster, scalable, and open tabular foundation model},
 year={2026}, eprint={2602.11139}, archivePrefix={arXiv},
 note={Version 2; published at ICML 2026},
 doi={10.48550/arXiv.2602.11139}, url={https://arxiv.org/abs/2602.11139}
}

@misc{ramanpfnv3,
 author={Pan, Xingyu and Wang, Huan and Guo, Jinjia and Zhao, Zhenlin and Dong, Siming and Lu, Jixi},
 title={{RamanPFN}: A physics-guided spectral foundation framework for in-context learning across diverse {Raman} applications},
 year={2026}, eprint={2608.02157}, archivePrefix={arXiv},
 note={Version 3, preprint},
 doi={10.48550/arXiv.2608.02157}, url={https://arxiv.org/abs/2608.02157v3}
}

@article{georgiev2024,
 author={Georgiev, Dimitar and Fern\'andez-Galiana, \'Alvaro and Pedersen, Simon Vilms and Papadopoulos, Georgios and Xie, Ruoxiao and Stevens, Molly M. and Barahona, Mauricio},
 title={Hyperspectral unmixing for {Raman} spectroscopy via physics-constrained autoencoders},
 journal={Proceedings of the National Academy of Sciences},
 year={2024}, volume={121}, number={45}, pages={e2407439121},
 doi={10.1073/pnas.2407439121}, url={https://www.pnas.org/doi/10.1073/pnas.2407439121}
}

@article{pca,
 author={Jolliffe, Ian T. and Cadima, Jorge},
 title={Principal component analysis: a review and recent developments},
 journal={Philosophical Transactions of the Royal Society A},
 year={2016}, volume={374}, number={2065}, pages={20150202},
 doi={10.1098/rsta.2015.0202}, url={https://doi.org/10.1098/rsta.2015.0202}
}

@article{pls,
 author={Wold, Svante and Sj\"ostr\"om, Michael and Eriksson, Lennart},
 title={{PLS}-regression: a basic tool of chemometrics},
 journal={Chemometrics and Intelligent Laboratory Systems},
 year={2001}, volume={58}, number={2}, pages={109--130},
 doi={10.1016/S0169-7439(01)00155-1}, url={https://www.sciencedirect.com/science/article/pii/S0169743901001551}
}

@article{thompson1987,
 author={Thompson, P. and Cox, D. E. and Hastings, J. B.},
 title={Rietveld refinement of {Debye--Scherrer} synchrotron {X}-ray data from {Al$_2$O$_3$}},
 journal={Journal of Applied Crystallography}, year={1987}, volume={20}, number={2}, pages={79--83},
 doi={10.1107/S0021889887087090}, url={https://doi.org/10.1107/S0021889887087090}
}

@article{lange2025,
 author={Lange, Christoph and Borisyak, Maxim and K{\"o}gler, Martin and Born, Stefan and Ziehe, Andreas and Neubauer, Peter and Bournazou, {M. Nicolas Cruz}},
 title={Comparing machine learning methods on {Raman} spectra from eight different spectrometers},
 journal={Spectrochimica Acta Part A: Molecular and Biomolecular Spectroscopy},
 volume={334}, pages={125861}, year={2025}, doi={10.1016/j.saa.2025.125861},
 url={https://doi.org/10.1016/j.saa.2025.125861}
}

@article{data_fornasaro_2020,
 author={Fornasaro, Stefano and Alsamad, Fatima and Baia, Monica and Batista de Carvalho, Luis A. E. and Beleites, Claudia and Byrne, Hugh J. and others},
 title={{Surface Enhanced Raman Spectroscopy for Quantitative Analysis: Results of a Large-Scale European Multi-Instrument Interlaboratory Study}},
 journal={Analytical Chemistry},
 publisher={American Chemical Society (ACS)},
 volume={92},
 number={5},
 pages={4053--4064},
 year={2020},
 doi={10.1021/acs.analchem.9b05658},
 url={https://doi.org/10.1021/acs.analchem.9b05658},
}

@article{data_bertazioli_2024,
 author={Bertazioli, Dario and Piazza, Marco and Carlomagno, Cristiano and Gualerzi, Alice and Bedoni, Marzia and Messina, Enza},
 title={{An integrated computational pipeline for machine learning-driven diagnosis based on Raman spectra of saliva samples}},
 journal={Computers in Biology and Medicine},
 publisher={Elsevier BV},
 volume={171},
 pages={108028},
 year={2024},
 doi={10.1016/j.compbiomed.2024.108028},
 url={https://doi.org/10.1016/j.compbiomed.2024.108028},
}

@misc{data_rini_2020,
 author={Rini, Stefano and Hiramatsu, Hirotsugu},
 title={{An efficient label-free analyte detection algorithm for time-resolved spectroscopy}},
 year={2020},
 doi={10.48550/arXiv.2011.07470},
 url={https://arxiv.org/abs/2011.07470},
 eprint={2011.07470},
}

@article{data_ho_2019,
 author={Ho, Chi-Sing and Jean, Neal and Hogan, Catherine A. and Blackmon, Lena and Jeffrey, Stefanie S. and Holodniy, Mark and others},
 title={{Rapid identification of pathogenic bacteria using Raman spectroscopy and deep learning}},
 journal={Nature Communications},
 publisher={Springer Science and Business Media LLC},
 volume={10},
 number={1},
 pages={4927},
 year={2019},
 doi={10.1038/s41467-019-12898-9},
 url={https://doi.org/10.1038/s41467-019-12898-9},
}

@article{data_lange_2026,
 author={Lange, Christoph and Altmann, Madeline and Stors, Daniel and Seidel, Simon and Moynahan, Kyle and Cai, Linda and others},
 title={{Deep learning for Raman spectroscopy: Benchmarking models for upstream bioprocess monitoring}},
 journal={Measurement},
 publisher={Elsevier BV},
 volume={258},
 pages={118884},
 year={2026},
 doi={10.1016/j.measurement.2025.118884},
 url={https://doi.org/10.1016/j.measurement.2025.118884},
}

@article{data_liang2025dataset,
 author={Liang, Jiechun and Ling, Jack and Xu, Limin and Zhu, Xi},
 title={{A Dataset of Raman and Infrared Spectra as an Extension to the ChEMBL}},
 journal={Scientific Data},
 publisher={Nature Publishing Group UK London},
 volume={12},
 number={1},
 pages={939},
 year={2025},
 doi={10.1038/s41597-025-05289-x},
 url={https://doi.org/10.1038/s41597-025-05289-x},
}

@article{data_xue_2025,
 author={Xue, Bingsen and Bi, Xinyuan and Dong, Zheyi and Xu, Yunzhe and Liang, Minghui and Fang, Xin and others},
 title={{Deep spectral component filtering as a foundation model for spectral analysis demonstrated in metabolic profiling}},
 journal={Nature Machine Intelligence},
 publisher={Springer Science and Business Media LLC},
 volume={7},
 number={5},
 pages={743--757},
 year={2025},
 doi={10.1038/s42256-025-01027-5},
 url={https://doi.org/10.1038/s42256-025-01027-5},
}

@article{data_lange_2025_bit,
 author={Lange, Christoph and Seidel, Simon and Altmann, Madeline and Stors, Daniel and Kemmer, Annina and Cai, Linda and others},
 title={{A Setup for Automatic Raman Measurements in High-Throughput Experimentation}},
 journal={Biotechnology and Bioengineering},
 publisher={Wiley},
 volume={122},
 number={10},
 pages={2751--2769},
 year={2025},
 doi={10.1002/bit.70006},
 url={https://doi.org/10.1002/bit.70006},
}

@article{data_voigt_2019,
 author={Voigt, Melanie and Legner, Robin and Haefner, Simon and Friesen, Anatoli and Wirtz, Alexander and Jaeger, Martin},
 title={{Using fieldable spectrometers and chemometric methods to determine RON of gasoline from petrol stations: A comparison of low-field 1H NMR@80 MHz, handheld RAMAN and benchtop NIR}},
 journal={Fuel},
 publisher={Elsevier BV},
 volume={236},
 pages={829--835},
 year={2019},
 doi={10.1016/j.fuel.2018.09.006},
 url={https://doi.org/10.1016/j.fuel.2018.09.006},
}

@article{data_legner_2019_ef,
 author={Legner, Robin and Voigt, Melanie and Wirtz, Alexander and Friesen, Anatoli and Haefner, Simon and Jaeger, Martin},
 title={{Using Compact Proton Nuclear Magnetic Resonance at 80 MHz and Vibrational Spectroscopies and Data Fusion for Research Octane Number and Gasoline Additive Determination}},
 journal={Energy \& Fuels},
 publisher={American Chemical Society (ACS)},
 volume={34},
 number={1},
 pages={103--110},
 year={2020},
 doi={10.1021/acs.energyfuels.9b02944},
 url={https://doi.org/10.1021/acs.energyfuels.9b02944},
}

@article{data_higgins_2023,
 author={Higgins, Samantha and Kurouski, Dmitry},
 title={{Surface-enhanced Raman spectroscopy enables highly accurate identification of different brands, types and colors of hair dyes}},
 journal={Talanta},
 publisher={Elsevier BV},
 volume={251},
 pages={123762},
 year={2023},
 doi={10.1016/j.talanta.2022.123762},
 url={https://doi.org/10.1016/j.talanta.2022.123762},
}

@misc{data_holman_2026,
 author={Holman, Aidan P. and Mechti, Audélia and Miller, Andie C. and Techer, Maeva A. and Goff, Nicolas K. and Song, Hojun and others},
 title={{Datasets for: Prediction of density-dependent phase state in the Desert Locust, Schistocerca gregaria, using resonance Raman spectroscopy of hemolymph and machine learning}},
 publisher={Zenodo},
 year={2026},
 doi={10.5281/zenodo.19653302},
 url={https://doi.org/10.5281/zenodo.19653302},
 note={Dataset, version 1},
}

@article{data_bi2024sersomes,
 author={Bi, Xinyuan and Wang, Jiayi and Xue, Bingsen and He, Chang and Liu, Fugang and Chen, Haoran and others},
 title={{SERSomes for metabolic phenotyping and prostate cancer diagnosis}},
 journal={Cell Reports Medicine},
 publisher={Elsevier},
 volume={5},
 number={6},
 pages={101579},
 year={2024},
 doi={10.1016/j.xcrm.2024.101579},
 url={https://doi.org/10.1016/j.xcrm.2024.101579},
}

@misc{ramanbench2026,
 author={Koddenbrock, Mario and Lange, Christoph and Legner, Robin and J{\"a}ger, Martin and K{\"o}gler, Martin and Bournazou, Mariano N. Cruz and others},
 title={{{RamanBench}: A Large-Scale Benchmark for Machine Learning on {Raman} Spectroscopy}},
 year={2026},
 doi={10.48550/arXiv.2605.02003},
 url={https://arxiv.org/abs/2605.02003v4},
 eprint={2605.02003},
 archivePrefix={arXiv},
 note={Version 4; journal reference: NeurIPS 2026},
}

@misc{tabpfn3,
 author={Grinsztajn, L{\'e}o and Fl{\"o}ge, Klemens and Key, Oscar and Birkel, Felix and Jund, Philipp and Roof, Brendan and others},
 title={{TabPFN-3}: Technical Report},
 year={2026}, eprint={2605.13986}, archivePrefix={arXiv},
 note={Version 3, 3 November 2026},
 doi={10.48550/arXiv.2605.13986}, url={https://arxiv.org/abs/2605.13986v3}
}

@misc{tabpfnextensions042,
 author={{Prior Labs}},
 title={{TabPFN Extensions}},
 year={2026}, note={Software, version 0.4.2},
 url={https://pypi.org/project/tabpfn-extensions/0.4.2/}
}

@article{barkov2026,
 author={Barkov, Viacheslav and Schmidinger, Jonas and Gebbers, Robin and Atzmueller, Martin},
 title={From field-scale to large-scale spectral libraries: Tabular foundation models in soil spectroscopy},
 journal={Geoderma}, volume={476}, pages={118138}, year={2026},
 doi={10.1016/j.geoderma.2026.118138}, url={https://arxiv.org/abs/2608.00608v2}
}

@misc{osco2026mspa,
 author={Osco, Lucas Prado and da Silva, Marcelo Santos and Silva, Filipe Vieira and Zhao, Liang and Ramos, Ana Paula Marques and Ferreira, Ednaldo Jose and de Medeiros, Roberto Dantas and Bendahan, Amaury Burlamaqui and Jorge, Lucio Andre de Castro},
 title={Morpho-Spectral Projection Analysis ({MSPA}) for Plant Spectroscopy},
 year={2026}, eprint={2611.24599}, archivePrefix={arXiv},
 note={Version 1, preprint},
 doi={10.48550/arXiv.2611.24599}, url={https://arxiv.org/abs/2611.24599v1}
}

@misc{feuer2023scaling,
 author={Feuer, Benjamin and Hegde, Chinmay and Cohen, Niv},
 title={Scaling {TabPFN}: Sketching and Feature Selection for Tabular Prior-Data Fitted Networks},
 year={2023}, eprint={2311.10609}, archivePrefix={arXiv},
 note={NeurIPS 2023 Table Representation Learning Workshop},
 doi={10.48550/arXiv.2311.10609}, url={https://arxiv.org/abs/2311.10609}
}

@misc{ye2025closer,
 author={Ye, Han-Jia and Liu, Si-Yang and Chao, Wei-Lun},
 title={A Closer Look at {TabPFN v2}: Understanding Its Strengths and Extending Its Capabilities},
 year={2025}, eprint={2502.17361}, archivePrefix={arXiv}, note={Version 2, preprint},
 doi={10.48550/arXiv.2502.17361}, url={https://arxiv.org/abs/2502.17361v2}
}

@misc{kolberg2026wide,
 author={Kolberg, Christopher and Kreuer, Jules and Huurdeman, Jonas and Ouaari, Sofiane and Eggensperger, Katharina and Pfeifer, Nico},
 title={{TabPFN-Wide}: Continued Pre-Training for Extreme Feature Counts},
 year={2026}, eprint={2510.06162}, archivePrefix={arXiv}, note={Version 2, preprint},
 doi={10.48550/arXiv.2510.06162}, url={https://arxiv.org/abs/2510.06162v2}
}

@misc{habib2026gotabpfn,
 author={Habib, Al Zadid Sultan Bin and Ahamed, Md Younus and Gyawali, Prashnna Kumar and Doretto, Gianfranco and Adjeroh, Donald A.},
 title={{GOTabPFN}: From Feature Ordering to Compact Tokenization for Tabular Foundation Models on High-Dimensional Data},
 year={2026}, eprint={2606.05441}, archivePrefix={arXiv},
 note={Accepted at ICML 2026}, doi={10.48550/arXiv.2606.05441},
 url={https://arxiv.org/abs/2606.05441v2}
}

@article{webbrobertson2012,
 author={Webb-Robertson, Bobbie-Jo M. and Bailey, Vanessa L. and Fansler, Sarah J. and Wilkins, Michael J. and Hess, Nancy J.},
 title={Spectral signatures for the classification of microbial species using {Raman} spectra},
 journal={Analytical and Bioanalytical Chemistry}, volume={404}, number={2}, pages={563--572}, year={2012},
 doi={10.1007/s00216-012-6152-y}, url={https://doi.org/10.1007/s00216-012-6152-y}
}

@article{keogh2001paa,
 author={Keogh, Eamonn and Chakrabarti, Kaushik and Pazzani, Michael and Mehrotra, Sharad},
 title={Dimensionality Reduction for Fast Similarity Search in Large Time Series Databases},
 journal={Knowledge and Information Systems}, volume={3}, number={3}, pages={263--286}, year={2001},
 doi={10.1007/PL00011669}, url={https://doi.org/10.1007/PL00011669}
}
\endgroup

\FloatBarrier
\clearpage
\linespread{1}\selectfont
\appendix
\renewcommand{\thetable}{A\arabic{table}}
\renewcommand{\theHtable}{appendix.\arabic{table}}
\setcounter{table}{0}
\captionsetup{font=footnotesize}
\renewcommand{\arraystretch}{.90}
\fontsize{9.5}{11}\selectfont
\section{Appendix}

\subsection{Results at the Common Widths}\label{app:common-widths}
Table~\ref{tab:common-width-targets} reports the predictive performance of all six methods for each of the 63 targets at the common feature widths. These are the individual results behind the averages in Table~\ref{tab:journal-v3-fixed-summary}.

{\footnotesize\setlength{\tabcolsep}{2.5pt}
\begin{longtable}{@{}L{44mm}rrrrrr@{}}
\caption{Predictive performance per target at the common feature widths of 96 for classification and 48 for regression. Classification rows give accuracy (\%) and regression rows give RMSE in response units, multiplied by $10^{3}$ where marked with $\times10^{-3}$. Subscripts give the sample SD across three matched splits. Bold marks the best unrounded mean, including ties.}\label{tab:common-width-targets} \\
\toprule
Dataset, target & Raw & RamanPFN-v3 & \textbf{PCA} & \textbf{PLS} & Binning & CNN Voigt \\
\midrule
\endfirsthead
\caption[]{Continued.} \\
\toprule
Dataset, target & Raw & RamanPFN-v3 & \textbf{PCA} & \textbf{PLS} & Binning & CNN Voigt \\
\midrule
\endhead
\multicolumn{7}{@{}l}{\emph{Classification}} \\*
Alzheimer's disease (saliva) & $98.99_{\pm0.50}$ & $98.41_{\pm0.25}$ & $99.42_{\pm0.25}$ & $87.39_{\pm2.0}$ & $\mathbf{99.57}_{\pm0.43}$ & $93.91_{\pm3.1}$ \\
Alzheimer's disease (serum) & $98.39_{\pm0.39}$ & $99.80_{\pm0.085}$ & $\mathbf{99.85}_{\pm0}$ & $98.63_{\pm0.34}$ & $99.80_{\pm0.085}$ & $99.56_{\pm0.39}$ \\
Bacteria & $84.69_{\pm0.29}$ & $95.00_{\pm0.19}$ & $95.08_{\pm0.11}$ & $\mathbf{95.73}_{\pm0.11}$ & $94.45_{\pm0.042}$ & $90.45_{\pm0.95}$ \\
ComFilE stroke & $99.83_{\pm0.19}$ & $99.88_{\pm0.12}$ & $\mathbf{99.92}_{\pm0.072}$ & $\mathbf{99.92}_{\pm0.072}$ & $\mathbf{99.92}_{\pm0.072}$ & $99.71_{\pm0.19}$ \\
COVID-19 (saliva) & $97.47_{\pm1.5}$ & $96.53_{\pm2.2}$ & $\mathbf{98.93}_{\pm0.31}$ & $95.33_{\pm0.76}$ & $98.40_{\pm0.20}$ & $84.47_{\pm3.4}$ \\
Hair dyes (SERS) & $\mathbf{100.00}_{\pm0}$ & $\mathbf{100.00}_{\pm0}$ & $\mathbf{100.00}_{\pm0}$ & $\mathbf{100.00}_{\pm0}$ & $\mathbf{100.00}_{\pm0}$ & $99.81_{\pm0.17}$ \\
Locust phase (hemolymph) & $\mathbf{99.97}_{\pm0.058}$ & $\mathbf{99.97}_{\pm0.058}$ & $\mathbf{99.97}_{\pm0.058}$ & $\mathbf{99.97}_{\pm0.058}$ & $\mathbf{99.97}_{\pm0.058}$ & $\mathbf{99.97}_{\pm0.058}$ \\
Prostate cancer (serum) & $99.79_{\pm0.17}$ & $99.89_{\pm0.023}$ & $99.83_{\pm0.100}$ & $99.81_{\pm0.046}$ & $\mathbf{99.96}_{\pm0.069}$ & $99.74_{\pm0.061}$ \\
\midrule
\multicolumn{7}{@{}l}{\emph{Regression}} \\*
Adenine (colloidal gold) & $0.0864_{\pm0.0085}$ & $\mathbf{0.0631}_{\pm0.0088}$ & $0.0867_{\pm0.0066}$ & $0.108_{\pm0.0044}$ & $0.0857_{\pm0.0068}$ & $0.0847_{\pm0.0087}$ \\
Adenine (solid gold) & $0.803_{\pm0.018}$ & $\mathbf{0.631}_{\pm0.062}$ & $0.708_{\pm0.011}$ & $0.889_{\pm0.015}$ & $0.795_{\pm0.018}$ & $0.796_{\pm0.036}$ \\
Amino acids (glycine) & $\mathbf{0.835}_{\pm0.042}$ & $0.869_{\pm0.090}$ & $0.860_{\pm0.029}$ & $1.03_{\pm0.058}$ & $0.839_{\pm0.031}$ & $0.867_{\pm0.055}$ \\
Amino acids (leucine) & $0.860_{\pm0.075}$ & $\mathbf{0.855}_{\pm0.082}$ & $0.864_{\pm0.070}$ & $0.897_{\pm0.10}$ & $0.860_{\pm0.082}$ & $0.862_{\pm0.079}$ \\
Amino acids (phenylalanine) & $0.864_{\pm0.029}$ & $0.856_{\pm0.024}$ & $0.858_{\pm0.015}$ & $\mathbf{0.855}_{\pm0.033}$ & $0.861_{\pm0.030}$ & $0.859_{\pm0.024}$ \\
Amino acids (tryptophan) & $0.804_{\pm0.0082}$ & $0.857_{\pm0.026}$ & $\mathbf{0.783}_{\pm0.021}$ & $0.803_{\pm0.13}$ & $0.805_{\pm0.022}$ & $0.808_{\pm0.015}$ \\
\multicolumn{7}{@{}l}{High-throughput biocatalysis (AXP)} \\*
\hspace*{1em}Adenosine & $1.01_{\pm0.030}$ & $0.755_{\pm0.15}$ & $\mathbf{0.616}_{\pm0.077}$ & $0.728_{\pm0.056}$ & $1.12_{\pm0.088}$ & $1.41_{\pm0.026}$ \\
\hspace*{1em}ADP & $1.20_{\pm0.092}$ & $\mathbf{0.705}_{\pm0.064}$ & $0.822_{\pm0.095}$ & $0.767_{\pm0.18}$ & $1.21_{\pm0.037}$ & $1.48_{\pm0.083}$ \\
\hspace*{1em}AMP & $0.895_{\pm0.12}$ & $\mathbf{0.689}_{\pm0.043}$ & $0.751_{\pm0.023}$ & $0.775_{\pm0.15}$ & $1.09_{\pm0.019}$ & $1.49_{\pm0.076}$ \\
\hspace*{1em}ATP & $0.797_{\pm0.083}$ & $0.794_{\pm0.069}$ & $\mathbf{0.604}_{\pm0.18}$ & $0.607_{\pm0.18}$ & $0.881_{\pm0.12}$ & $1.51_{\pm0.017}$ \\
\multicolumn{7}{@{}l}{Bioprocess analytes (Anton, 532 nm)} \\*
\hspace*{1em}Glucose & $0.761_{\pm0.52}$ & $0.537_{\pm0.16}$ & $\mathbf{0.313}_{\pm0.31}$ & $1.35_{\pm0.40}$ & $0.531_{\pm0.44}$ & $0.672_{\pm0.12}$ \\
\hspace*{1em}Acetate & $0.0772_{\pm0.022}$ & $\mathbf{0.0280}_{\pm0.011}$ & $0.0599_{\pm0.042}$ & $0.436_{\pm0.019}$ & $0.0589_{\pm0.026}$ & $0.153_{\pm0.043}$ \\
\hspace*{1em}Magnesium sulfate ($\times10^{-3}$) & $49.4_{\pm13}$ & $42.8_{\pm12}$ & $\mathbf{23.6}_{\pm5.3}$ & $64.4_{\pm17}$ & $40.7_{\pm6.1}$ & $464_{\pm111}$ \\
\multicolumn{7}{@{}l}{Bioprocess analytes (Anton, 785 nm)} \\*
\hspace*{1em}Glucose & $0.0823_{\pm0.022}$ & $0.313_{\pm0.014}$ & $0.0522_{\pm0.0057}$ & $1.93_{\pm0.30}$ & $\mathbf{0.0463}_{\pm0.0019}$ & $1.35_{\pm0.43}$ \\
\hspace*{1em}Acetate ($\times10^{-3}$) & $32.2_{\pm4.0}$ & $89.4_{\pm18}$ & $37.5_{\pm14}$ & $226_{\pm30}$ & $\mathbf{20.4}_{\pm11}$ & $162_{\pm17}$ \\
\hspace*{1em}Magnesium sulfate ($\times10^{-3}$) & $42.8_{\pm13}$ & $41.3_{\pm20}$ & $20.3_{\pm2.8}$ & $336_{\pm216}$ & $\mathbf{20.1}_{\pm3.6}$ & $142_{\pm84}$ \\
\multicolumn{7}{@{}l}{Bioprocess analytes (Metrohm)} \\*
\hspace*{1em}Glucose & $0.233_{\pm0.13}$ & $0.0699_{\pm0.029}$ & $\mathbf{0.0667}_{\pm0.064}$ & $1.18_{\pm0.54}$ & $0.121_{\pm0.020}$ & $0.683_{\pm0.45}$ \\
\hspace*{1em}Acetate ($\times10^{-3}$) & $25.1_{\pm10}$ & $8.68_{\pm1.1}$ & $\mathbf{6.39}_{\pm1.2}$ & $259_{\pm8.0}$ & $26.5_{\pm11}$ & $281_{\pm98}$ \\
\hspace*{1em}Magnesium sulfate ($\times10^{-3}$) & $16.1_{\pm6.2}$ & $9.78_{\pm2.8}$ & $9.22_{\pm5.1}$ & $219_{\pm107}$ & $10.6_{\pm5.8}$ & $\mathbf{8.95}_{\pm0.40}$ \\
\multicolumn{7}{@{}l}{Bioprocess analytes (Mettler Toledo)} \\*
\hspace*{1em}Glucose & $0.0715_{\pm0.038}$ & $0.101_{\pm0.055}$ & $\mathbf{0.0373}_{\pm0.018}$ & $0.0704_{\pm0.017}$ & $0.0675_{\pm0.050}$ & $0.263_{\pm0.23}$ \\
\hspace*{1em}Acetate ($\times10^{-3}$) & $\mathbf{29.0}_{\pm23}$ & $35.5_{\pm30}$ & $39.9_{\pm60}$ & $40.1_{\pm31}$ & $32.3_{\pm24}$ & $43.4_{\pm30}$ \\
\hspace*{1em}Magnesium sulfate ($\times10^{-3}$) & $38.4_{\pm44}$ & $\mathbf{18.2}_{\pm21}$ & $65.8_{\pm87}$ & $61.4_{\pm79}$ & $64.8_{\pm58}$ & $168_{\pm154}$ \\
\multicolumn{7}{@{}l}{Bioprocess analytes (tec5)} \\*
\hspace*{1em}Glucose ($\times10^{-3}$) & $30.7_{\pm3.6}$ & $32.8_{\pm8.0}$ & $\mathbf{21.8}_{\pm1.5}$ & $25.0_{\pm9.6}$ & $31.0_{\pm4.8}$ & $68.6_{\pm32}$ \\
\hspace*{1em}Acetate ($\times10^{-3}$) & $8.64_{\pm2.9}$ & $11.1_{\pm3.3}$ & $10.3_{\pm1.9}$ & $12.9_{\pm5.2}$ & $\mathbf{7.55}_{\pm4.1}$ & $77.5_{\pm23}$ \\
\hspace*{1em}Magnesium sulfate ($\times10^{-3}$) & $7.75_{\pm1.7}$ & $7.85_{\pm1.3}$ & $6.30_{\pm1.1}$ & $13.1_{\pm4.3}$ & $\mathbf{5.51}_{\pm0.42}$ & $24.9_{\pm25}$ \\
\multicolumn{7}{@{}l}{Bioprocess analytes (Timegate)} \\*
\hspace*{1em}Glucose & $1.59_{\pm0.77}$ & $\mathbf{1.06}_{\pm0.71}$ & $1.16_{\pm0.74}$ & $2.17_{\pm0.69}$ & $1.22_{\pm0.96}$ & $2.73_{\pm0.56}$ \\
\hspace*{1em}Acetate & $0.308_{\pm0.033}$ & $\mathbf{0.271}_{\pm0.050}$ & $0.282_{\pm0.047}$ & $0.399_{\pm0.016}$ & $0.320_{\pm0.060}$ & $0.672_{\pm0.12}$ \\
\hspace*{1em}Magnesium sulfate & $0.272_{\pm0.035}$ & $\mathbf{0.137}_{\pm0.023}$ & $0.219_{\pm0.039}$ & $0.235_{\pm0.054}$ & $0.276_{\pm0.030}$ & $0.254_{\pm0.071}$ \\
\multicolumn{7}{@{}l}{Bioprocess analytes (Tornado)} \\*
\hspace*{1em}Glucose & $0.0879_{\pm0.045}$ & $\mathbf{0.0292}_{\pm0.0024}$ & $0.0738_{\pm0.10}$ & $0.380_{\pm0.037}$ & $0.0752_{\pm0.096}$ & $0.182_{\pm0.28}$ \\
\hspace*{1em}Acetate ($\times10^{-3}$) & $6.94_{\pm8.0}$ & $10.3_{\pm6.3}$ & $23.6_{\pm33}$ & $172_{\pm35}$ & $\mathbf{4.42}_{\pm3.4}$ & $14.4_{\pm21}$ \\
\hspace*{1em}Magnesium sulfate ($\times10^{-3}$) & $34.1_{\pm35}$ & $8.98_{\pm3.6}$ & $9.10_{\pm5.9}$ & $219_{\pm210}$ & $12.9_{\pm14}$ & $\mathbf{7.66}_{\pm0.56}$ \\
\multicolumn{7}{@{}l}{Bioprocess substrates} \\*
\hspace*{1em}Phosphate & $0.513_{\pm0.018}$ & $0.367_{\pm0.061}$ & $\mathbf{0.316}_{\pm0.046}$ & $0.437_{\pm0.020}$ & $0.411_{\pm0.026}$ & $0.544_{\pm0.098}$ \\
\hspace*{1em}Sulfate & $0.354_{\pm0.016}$ & $0.321_{\pm0.015}$ & $\mathbf{0.260}_{\pm0.014}$ & $0.384_{\pm0.034}$ & $0.353_{\pm0.0033}$ & $0.401_{\pm0.025}$ \\
\multicolumn{7}{@{}l}{ChEMBL molecules} \\*
\hspace*{1em}Energy gap ($\times10^{-3}$) & $14.4_{\pm0.097}$ & $14.3_{\pm0.069}$ & $16.3_{\pm0.11}$ & $16.6_{\pm0.041}$ & $\mathbf{14.0}_{\pm0.12}$ & $18.0_{\pm0.14}$ \\
\hspace*{1em}HOMO energy ($\times10^{-3}$) & $10.6_{\pm0.073}$ & $10.9_{\pm0.033}$ & $12.9_{\pm0.10}$ & $12.5_{\pm0.11}$ & $\mathbf{10.4}_{\pm0.042}$ & $13.9_{\pm0.078}$ \\
\hspace*{1em}LUMO energy ($\times10^{-3}$) & $13.9_{\pm0.013}$ & $13.5_{\pm0.020}$ & $16.6_{\pm0.11}$ & $16.6_{\pm0.17}$ & $\mathbf{13.1}_{\pm0.091}$ & $18.6_{\pm0.42}$ \\
\hspace*{1em}Isotropic polarizability & $\mathbf{20.8}_{\pm0.55}$ & $29.6_{\pm0.47}$ & $32.5_{\pm0.31}$ & $30.5_{\pm0.27}$ & $21.4_{\pm0.37}$ & $33.7_{\pm1.5}$ \\
\hspace*{1em}Heat capacity & $\mathbf{8.28}_{\pm0.028}$ & $11.4_{\pm0.12}$ & $13.5_{\pm0.073}$ & $12.6_{\pm0.060}$ & $9.17_{\pm0.058}$ & $14.2_{\pm0.098}$ \\
\hspace*{1em}Total dipole moment & $2.36_{\pm0.021}$ & $2.19_{\pm0.0054}$ & $2.29_{\pm0.0040}$ & $2.30_{\pm0.0045}$ & $\mathbf{2.17}_{\pm0.0014}$ & $2.42_{\pm0.013}$ \\
\textit{E. coli} fermentation (acetate) & $0.168_{\pm0.050}$ & $\mathbf{0.112}_{\pm0.031}$ & $0.118_{\pm0.039}$ & $0.169_{\pm0.023}$ & $0.170_{\pm0.055}$ & $0.221_{\pm0.013}$ \\
\multicolumn{7}{@{}l}{\textit{E. coli} metabolites} \\*
\hspace*{1em}Glucose & $0.504_{\pm0.067}$ & $0.467_{\pm0.013}$ & $\mathbf{0.326}_{\pm0.026}$ & $0.461_{\pm0.054}$ & $0.358_{\pm0.032}$ & $0.752_{\pm0.030}$ \\
\hspace*{1em}Sodium acetate & $0.133_{\pm0.0036}$ & $0.118_{\pm0.0015}$ & $\mathbf{0.0690}_{\pm0.0042}$ & $0.111_{\pm0.015}$ & $0.0954_{\pm0.0028}$ & $0.277_{\pm0.049}$ \\
\multicolumn{7}{@{}l}{\textit{E. coli} metabolites (Dig4Bio)} \\*
\hspace*{1em}Glucose & $0.798_{\pm0.092}$ & $0.768_{\pm0.076}$ & $\mathbf{0.546}_{\pm0.16}$ & $1.10_{\pm0.11}$ & $0.721_{\pm0.088}$ & $1.21_{\pm0.12}$ \\
\hspace*{1em}Sodium acetate & $0.204_{\pm0.036}$ & $0.170_{\pm0.020}$ & $\mathbf{0.157}_{\pm0.030}$ & $0.235_{\pm0.026}$ & $0.215_{\pm0.025}$ & $0.458_{\pm0.023}$ \\
\hspace*{1em}Magnesium acetate & $0.247_{\pm0.030}$ & $0.225_{\pm0.0060}$ & $\mathbf{0.194}_{\pm0.020}$ & $0.388_{\pm0.038}$ & $0.236_{\pm0.031}$ & $0.463_{\pm0.032}$ \\
Fuel (benchtop) & $0.850_{\pm0.34}$ & $0.820_{\pm0.26}$ & $0.972_{\pm0.43}$ & $\mathbf{0.734}_{\pm0.097}$ & $0.781_{\pm0.083}$ & $1.24_{\pm0.28}$ \\
Fuel (handheld) & $\mathbf{0.752}_{\pm0.46}$ & $0.884_{\pm0.49}$ & $0.901_{\pm0.52}$ & $0.835_{\pm0.37}$ & $0.906_{\pm0.56}$ & $0.897_{\pm0.50}$ \\
\multicolumn{7}{@{}l}{High-SNR sugars} \\*
\hspace*{1em}Sucrose ($\times10^{-3}$) & $0.696_{\pm0.21}$ & $\mathbf{0.357}_{\pm0.066}$ & $2.44_{\pm0.15}$ & $3.41_{\pm0.16}$ & $11.1_{\pm2.3}$ & $15.8_{\pm5.5}$ \\
\hspace*{1em}Fructose ($\times10^{-3}$) & $\mathbf{0.895}_{\pm0.36}$ & $4.32_{\pm0.58}$ & $1.94_{\pm0.54}$ & $1.77_{\pm0.55}$ & $4.35_{\pm1.5}$ & $13.0_{\pm4.5}$ \\
\hspace*{1em}Maltose ($\times10^{-3}$) & $1.64_{\pm0.45}$ & $1.53_{\pm0.52}$ & $\mathbf{0.522}_{\pm0.13}$ & $6.19_{\pm1.5}$ & $14.1_{\pm1.4}$ & $12.3_{\pm2.8}$ \\
\hspace*{1em}Glucose ($\times10^{-3}$) & $3.82_{\pm0.21}$ & $1.20_{\pm0.62}$ & $\mathbf{0.792}_{\pm0.33}$ & $5.90_{\pm1.3}$ & $7.32_{\pm3.1}$ & $14.8_{\pm4.4}$ \\
\multicolumn{7}{@{}l}{Low-SNR sugars} \\*
\hspace*{1em}Sucrose ($\times10^{-3}$) & $9.91_{\pm0.17}$ & $7.67_{\pm5.8}$ & $\mathbf{3.79}_{\pm1.1}$ & $6.51_{\pm0.62}$ & $35.5_{\pm1.6}$ & $17.1_{\pm8.0}$ \\
\hspace*{1em}Fructose ($\times10^{-3}$) & $9.84_{\pm0.28}$ & $\mathbf{4.40}_{\pm4.3}$ & $8.77_{\pm8.2}$ & $11.4_{\pm9.0}$ & $20.8_{\pm0.48}$ & $13.7_{\pm0.81}$ \\
\hspace*{1em}Maltose ($\times10^{-3}$) & $17.0_{\pm0.20}$ & $7.25_{\pm1.1}$ & $\mathbf{4.58}_{\pm0.93}$ & $6.47_{\pm0.53}$ & $25.9_{\pm2.0}$ & $14.7_{\pm1.4}$ \\
\hspace*{1em}Glucose ($\times10^{-3}$) & $20.6_{\pm0.98}$ & $10.9_{\pm0.56}$ & $\mathbf{4.82}_{\pm1.00}$ & $8.91_{\pm2.1}$ & $21.9_{\pm0.79}$ & $15.2_{\pm3.4}$ \\
\bottomrule
\end{longtable}
}

\subsection{Computational Cost}\label{app:workflow-timing}
Table~\ref{tab:conference-v3-default-cost} separates total time from downstream time, which covers only fitting and prediction. Most of the additional time of PLS is spent on fitting the projection. For bacterial identification, PLS and PCA have similar downstream times, but the total time of PLS is more than twice as long. The CNN pseudo-Voigt encoder shows the same pattern, with short downstream times and long preparation. PCA is faster than this encoder on all 55 regression targets. Contiguous binning is faster than PCA on 48 of them, and PCA has lower RMSE on 29 of those 48.

We also consider a task-dependent configuration that uses PLS with 96 features for classification and PCA with 48 features for regression. We evaluate it on eleven targets from the bacteria, bioprocess substrate, and two sugar datasets, where it is 1.6 to 12.2 times faster than RamanPFN-v3. Using PCA throughout on the same targets gives speedups of 4.0 to 12.2, and the lower minimum of the first configuration is due to fitting PLS on bacteria.

Table~\ref{tab:gpu-targets} reports peak GPU memory for all 63 targets. Both CompactRaman variants use less memory than raw spectra on every target.

{\footnotesize\setlength{\tabcolsep}{1.5pt}
\begin{longtable}{@{}L{32mm}rrrrrrrr@{}}
\caption{Computation timing for the 31 datasets and 63 targets in Table~\ref{tab:conference-sources}. Each method cell gives total time / downstream time in seconds, averaged over three matched splits. The four compression methods use 96 features for classification and 48 for regression. The final columns divide the mean time of RamanPFN-v3 or raw spectra by that of CompactRaman--PCA. Bold marks the lowest unrounded mean for each timing measure and target, including ties.}\label{tab:conference-v3-default-cost} \\
\toprule
Dataset, target & Raw & RamanPFN-v3 & \textbf{PCA} & \textbf{PLS} & Binning & CNN Voigt & vs v3 & vs raw \\
\midrule
\endfirsthead
\caption[]{Continued.} \\
\toprule
Dataset, target & Raw & RamanPFN-v3 & \textbf{PCA} & \textbf{PLS} & Binning & CNN Voigt & vs v3 & vs raw \\
\midrule
\endhead
\multicolumn{9}{@{}l}{\emph{Classification subset (8 of 31 datasets)}} \\*
Alzheimer's disease (saliva) & $5.5$ / $5.4$ & $13.2$ / $7.7$ & \best{$4.8$} / $4.5$ & $7.4$ / $6.2$ & $5.2$ / $5.2$ & $14.9$ / \best{$4.2$} & $2.75\times$ & $1.15\times$ \\
Alzheimer's disease (serum) & $6.5$ / $6.5$ & $24.2$ / $13.8$ & \best{$3.8$} / \best{$3.4$} & $10.0$ / $7.8$ & $4.0$ / $3.9$ & $35.4$ / $4.5$ & $6.37\times$ & $1.72\times$ \\
Bacteria & $160.5$ / $160.2$ & $415.8$ / $164.9$ & $100.4$ / $97.4$ & $259.8$ / $99.4$ & \best{$97.8$} / $97.3$ & $785.8$ / \best{$95.4$} & $4.14\times$ & $1.60\times$ \\
ComFilE stroke & $6.5$ / $6.5$ & $24.7$ / $13.7$ & \best{$4.0$} / \best{$3.4$} & $13.6$ / $7.5$ & $4.0$ / $3.9$ & $41.0$ / $3.9$ & $6.23\times$ & $1.64\times$ \\
COVID-19 (saliva) & $7.9$ / $7.9$ & $21.0$ / $10.3$ & \best{$5.7$} / $5.3$ & $11.2$ / $7.8$ & $6.3$ / $6.1$ & $27.8$ / \best{$4.8$} & $3.69\times$ & $1.39\times$ \\
Hair dyes (SERS) & $5.6$ / $5.6$ & $16.9$ / $7.7$ & $4.9$ / $4.5$ & $9.2$ / $6.3$ & \best{$4.4$} / $4.4$ & $20.4$ / \best{$4.4$} & $3.43\times$ & $1.14\times$ \\
Locust phase (hemolymph) & $6.2$ / $6.2$ & $27.9$ / $12.0$ & $3.5$ / $3.0$ & $15.2$ / $7.1$ & \best{$3.0$} / \best{$3.0$} & $48.9$ / $3.4$ & $7.88\times$ & $1.76\times$ \\
Prostate cancer (serum) & $8.1$ / $8.0$ & $45.4$ / $15.5$ & $5.8$ / $4.8$ & $16.0$ / $8.4$ & \best{$4.8$} / $4.7$ & $119.0$ / \best{$4.1$} & $7.82\times$ & $1.39\times$ \\
\midrule
\multicolumn{9}{@{}l}{\emph{Regression subset (23 of 31 datasets)}} \\*
Adenine (colloidal gold) & \best{$4.5$} / $4.5$ & $8.8$ / $6.3$ & $4.6$ / $4.5$ & $6.7$ / $5.8$ & $4.6$ / $4.6$ & $6.1$ / \best{$3.9$} & $1.90\times$ & $0.99\times$ \\
Adenine (solid gold) & $5.2$ / $5.2$ & $11.0$ / $7.3$ & $4.9$ / $4.5$ & $6.8$ / $5.8$ & \best{$4.6$} / $4.6$ & $11.6$ / \best{$4.1$} & $2.24\times$ & $1.06\times$ \\
Amino acids (glycine) & $5.2$ / $5.1$ & $13.5$ / $10.0$ & $4.9$ / $4.8$ & $6.6$ / $5.8$ & \best{$4.4$} / $4.4$ & $5.3$ / \best{$4.1$} & $2.74\times$ & $1.05\times$ \\
Amino acids (leucine) & $5.2$ / $5.1$ & $12.9$ / $9.6$ & $4.4$ / $4.3$ & $6.7$ / $5.7$ & \best{$4.3$} / $4.2$ & $5.6$ / \best{$4.1$} & $2.94\times$ & $1.18\times$ \\
Amino acids (phenylalanine) & $5.2$ / $5.1$ & $12.8$ / $9.3$ & $4.7$ / $4.6$ & $6.7$ / $5.7$ & \best{$4.3$} / $4.3$ & $5.1$ / \best{$3.9$} & $2.71\times$ & $1.09\times$ \\
Amino acids (tryptophan) & $5.2$ / $5.1$ & $13.6$ / $9.8$ & \best{$4.3$} / $4.1$ & $6.7$ / $5.8$ & $4.8$ / $4.7$ & $4.3$ / \best{$3.2$} & $3.20\times$ & $1.21\times$ \\
\multicolumn{9}{@{}l}{High-throughput biocatalysis (AXP)} \\*
\hspace*{1em}Adenosine & $8.7$ / $8.7$ & $12.8$ / $6.9$ & $4.6$ / $4.4$ & $6.2$ / $5.3$ & \best{$3.9$} / $3.9$ & $6.7$ / \best{$3.4$} & $2.76\times$ & $1.88\times$ \\*
\hspace*{1em}ADP & $8.7$ / $8.7$ & $13.1$ / $7.0$ & $4.3$ / $4.1$ & $6.2$ / $5.3$ & \best{$4.1$} / $4.0$ & $6.4$ / \best{$3.0$} & $3.07\times$ & $2.04\times$ \\*
\hspace*{1em}AMP & $8.7$ / $8.7$ & $13.2$ / $7.0$ & $4.5$ / $4.3$ & $6.3$ / $5.3$ & \best{$3.9$} / $3.9$ & $6.6$ / \best{$3.2$} & $2.94\times$ & $1.94\times$ \\*
\hspace*{1em}ATP & $8.7$ / $8.7$ & $12.8$ / $6.9$ & $4.7$ / $4.5$ & $6.3$ / $5.3$ & \best{$3.9$} / $3.9$ & $6.3$ / \best{$2.9$} & $2.74\times$ & $1.86\times$ \\
\multicolumn{9}{@{}l}{Bioprocess analytes (Anton, 532 nm)} \\*
\hspace*{1em}Glucose & $5.5$ / $5.5$ & $12.3$ / $7.3$ & \best{$4.6$} / $4.4$ & $6.7$ / $5.8$ & $4.8$ / $4.7$ & $5.9$ / \best{$3.2$} & $2.69\times$ & $1.20\times$ \\*
\hspace*{1em}Acetate & $5.5$ / $5.4$ & $11.9$ / $7.4$ & $4.8$ / $4.6$ & $6.8$ / $5.8$ & \best{$4.6$} / $4.6$ & $5.9$ / \best{$3.3$} & $2.50\times$ & $1.15\times$ \\*
\hspace*{1em}Magnesium sulfate & $5.5$ / $5.5$ & $11.5$ / $7.3$ & $4.9$ / $4.6$ & $6.8$ / $5.8$ & \best{$4.4$} / $4.4$ & $6.4$ / \best{$3.7$} & $2.35\times$ & $1.13\times$ \\
\multicolumn{9}{@{}l}{Bioprocess analytes (Anton, 785 nm)} \\*
\hspace*{1em}Glucose & $5.2$ / $5.1$ & $13.3$ / $9.4$ & $4.7$ / $4.4$ & $6.9$ / $5.8$ & \best{$4.4$} / $4.4$ & $6.5$ / \best{$3.9$} & $2.85\times$ & $1.11\times$ \\*
\hspace*{1em}Acetate & $5.2$ / $5.2$ & $13.3$ / $9.4$ & $4.6$ / $4.4$ & $6.8$ / $5.8$ & \best{$4.4$} / \best{$4.4$} & $7.2$ / $4.5$ & $2.89\times$ & $1.12\times$ \\*
\hspace*{1em}Magnesium sulfate & $5.2$ / $5.1$ & $13.3$ / $9.4$ & $4.6$ / $4.4$ & $6.7$ / $5.7$ & \best{$4.6$} / $4.6$ & $7.0$ / \best{$4.2$} & $2.89\times$ & $1.13\times$ \\
\multicolumn{9}{@{}l}{Bioprocess analytes (Metrohm)} \\*
\hspace*{1em}Glucose & $5.6$ / $5.6$ & $13.1$ / $7.4$ & \best{$4.7$} / $4.4$ & $6.8$ / $5.8$ & $4.8$ / $4.7$ & $7.3$ / \best{$3.6$} & $2.80\times$ & $1.20\times$ \\*
\hspace*{1em}Acetate & $5.7$ / $5.6$ & $13.4$ / $7.5$ & $5.0$ / $4.6$ & $6.7$ / $5.8$ & \best{$4.4$} / $4.4$ & $7.9$ / \best{$4.2$} & $2.70\times$ & $1.14\times$ \\*
\hspace*{1em}Magnesium sulfate & $5.7$ / $5.6$ & $12.4$ / $7.4$ & $4.7$ / $4.4$ & $6.8$ / $5.8$ & \best{$4.6$} / $4.6$ & $7.3$ / \best{$3.4$} & $2.65\times$ & $1.21\times$ \\
\multicolumn{9}{@{}l}{Bioprocess analytes (Mettler Toledo)} \\*
\hspace*{1em}Glucose & $6.2$ / $6.2$ & $12.8$ / $6.5$ & $5.4$ / $4.6$ & $6.7$ / $5.8$ & \best{$4.6$} / $4.6$ & $6.8$ / \best{$4.1$} & $2.38\times$ & $1.15\times$ \\*
\hspace*{1em}Acetate & $6.2$ / $6.2$ & $12.8$ / $6.5$ & $5.1$ / $4.6$ & $6.8$ / $5.8$ & \best{$4.4$} / $4.4$ & $6.8$ / \best{$4.1$} & $2.51\times$ & $1.21\times$ \\*
\hspace*{1em}Magnesium sulfate & $6.2$ / $6.1$ & $12.7$ / $6.5$ & $5.2$ / $4.4$ & $6.7$ / $5.7$ & \best{$4.4$} / $4.4$ & $6.2$ / \best{$3.6$} & $2.43\times$ & $1.19\times$ \\
\multicolumn{9}{@{}l}{Bioprocess analytes (tec5)} \\*
\hspace*{1em}Glucose & $6.2$ / $6.2$ & $13.7$ / $7.4$ & $4.8$ / $4.4$ & $6.8$ / $5.8$ & \best{$4.8$} / $4.7$ & $8.2$ / \best{$4.4$} & $2.86\times$ & $1.29\times$ \\*
\hspace*{1em}Acetate & $6.2$ / $6.2$ & $13.8$ / $7.3$ & $4.8$ / $4.4$ & $6.8$ / $5.8$ & \best{$4.6$} / $4.5$ & $8.0$ / \best{$4.2$} & $2.87\times$ & $1.29\times$ \\*
\hspace*{1em}Magnesium sulfate & $6.2$ / $6.2$ & $14.5$ / $7.3$ & $5.2$ / $4.6$ & $6.8$ / $5.8$ & \best{$4.6$} / $4.6$ & $8.2$ / \best{$4.4$} & $2.78\times$ & $1.19\times$ \\
\multicolumn{9}{@{}l}{Bioprocess analytes (Timegate)} \\*
\hspace*{1em}Glucose & $4.8$ / $4.7$ & $9.6$ / $7.2$ & \best{$4.0$} / \best{$3.9$} & $6.9$ / $5.8$ & $4.2$ / $4.2$ & $6.1$ / $4.3$ & $2.40\times$ & $1.20\times$ \\*
\hspace*{1em}Acetate & $4.8$ / $4.7$ & $10.1$ / $7.4$ & \best{$4.3$} / $4.2$ & $7.1$ / $5.9$ & $4.5$ / $4.5$ & $5.3$ / \best{$3.7$} & $2.35\times$ & $1.12\times$ \\*
\hspace*{1em}Magnesium sulfate & $4.8$ / $4.7$ & $9.7$ / $7.2$ & $4.8$ / $4.7$ & $6.7$ / $5.8$ & \best{$4.2$} / $4.1$ & $5.3$ / \best{$3.7$} & $2.01\times$ & $0.99\times$ \\
\multicolumn{9}{@{}l}{Bioprocess analytes (Tornado)} \\*
\hspace*{1em}Glucose & $5.8$ / $5.7$ & $13.7$ / $6.5$ & $4.9$ / $4.4$ & $6.7$ / $5.7$ & \best{$4.6$} / $4.6$ & $7.9$ / \best{$4.0$} & $2.81\times$ & $1.18\times$ \\*
\hspace*{1em}Acetate & $5.8$ / $5.7$ & $13.4$ / $6.4$ & $5.0$ / $4.6$ & $6.8$ / $5.8$ & \best{$4.6$} / $4.6$ & $7.0$ / \best{$3.2$} & $2.67\times$ & $1.15\times$ \\*
\hspace*{1em}Magnesium sulfate & $5.8$ / $5.7$ & $13.8$ / $6.5$ & $4.9$ / $4.5$ & $6.8$ / $5.8$ & \best{$4.8$} / $4.7$ & $7.6$ / \best{$3.7$} & $2.84\times$ & $1.18\times$ \\
\multicolumn{9}{@{}l}{Bioprocess substrates} \\*
\hspace*{1em}Phosphate & $9.9$ / $9.8$ & $40.3$ / $10.0$ & $4.2$ / $3.5$ & $9.9$ / $6.8$ & \best{$3.5$} / \best{$3.4$} & $67.8$ / $4.4$ & $9.51\times$ & $2.33\times$ \\*
\hspace*{1em}Sulfate & $9.9$ / $9.8$ & $40.1$ / $10.1$ & $3.6$ / $3.0$ & $9.8$ / $6.8$ & \best{$3.0$} / \best{$2.9$} & $66.7$ / $4.9$ & $11.21\times$ & $2.77\times$ \\
\multicolumn{9}{@{}l}{ChEMBL molecules} \\*
\hspace*{1em}Energy gap & $146.4$ / $145.7$ & $424.3$ / $61.5$ & $35.2$ / $30.6$ & $78.0$ / $34.6$ & \best{$31.0$} / \best{$30.2$} & $1300.6$ / $30.4$ & $12.06\times$ & $4.16\times$ \\*
\hspace*{1em}HOMO energy & $146.5$ / $145.8$ & $424.9$ / $61.3$ & $34.8$ / \best{$30.1$} & $78.4$ / $34.7$ & \best{$30.9$} / $30.1$ & $1300.1$ / $30.6$ & $12.20\times$ & $4.20\times$ \\*
\hspace*{1em}LUMO energy & $146.6$ / $145.9$ & $424.3$ / $61.3$ & $35.4$ / $30.7$ & $77.3$ / $34.3$ & \best{$31.0$} / \best{$30.1$} & $1290.4$ / $31.8$ & $11.98\times$ & $4.14\times$ \\*
\hspace*{1em}Isotropic polarizability & $147.2$ / $146.5$ & $424.8$ / $61.3$ & $34.9$ / $30.2$ & $77.9$ / $34.5$ & \best{$31.0$} / \best{$30.1$} & $1291.0$ / $30.4$ & $12.19\times$ & $4.22\times$ \\*
\hspace*{1em}Heat capacity & $148.3$ / $147.6$ & $426.0$ / $61.5$ & $34.8$ / \best{$30.2$} & $77.9$ / $34.5$ & \best{$31.0$} / $30.2$ & $1291.2$ / $30.9$ & $12.23\times$ & $4.26\times$ \\*
\hspace*{1em}Total dipole moment & $144.1$ / $143.3$ & $425.2$ / $61.4$ & $34.8$ / \best{$30.1$} & $77.8$ / $34.4$ & \best{$32.4$} / $31.6$ & $1289.0$ / $30.8$ & $12.21\times$ & $4.14\times$ \\
\textit{E. coli} fermentation (acetate) & $5.1$ / $5.1$ & $12.9$ / $7.5$ & $4.9$ / $4.6$ & $7.2$ / $5.8$ & \best{$4.8$} / $4.7$ & $7.7$ / \best{$3.9$} & $2.64\times$ & $1.05\times$ \\
\multicolumn{9}{@{}l}{\textit{E. coli} metabolites} \\*
\hspace*{1em}Glucose & $5.0$ / $4.8$ & $14.4$ / $7.2$ & $4.1$ / $3.9$ & $6.2$ / $5.2$ & \best{$4.0$} / $4.0$ & $20.8$ / \best{$3.3$} & $3.51\times$ & $1.21\times$ \\*
\hspace*{1em}Sodium acetate & $4.9$ / $4.9$ & $13.8$ / $7.1$ & $4.1$ / $3.9$ & $6.3$ / $5.2$ & \best{$4.0$} / $4.0$ & $20.7$ / \best{$3.1$} & $3.37\times$ & $1.19\times$ \\
\multicolumn{9}{@{}l}{\textit{E. coli} metabolites (Dig4Bio)} \\*
\hspace*{1em}Glucose & $4.6$ / $4.6$ & $12.3$ / $7.2$ & $4.5$ / $4.3$ & $6.3$ / $5.3$ & \best{$3.9$} / $3.9$ & $7.2$ / \best{$3.4$} & $2.74\times$ & $1.03\times$ \\*
\hspace*{1em}Sodium acetate & $4.6$ / $4.6$ & $13.0$ / $7.3$ & $4.1$ / $3.9$ & $6.3$ / $5.3$ & \best{$3.9$} / $3.9$ & $7.3$ / \best{$3.5$} & $3.16\times$ & $1.13\times$ \\*
\hspace*{1em}Magnesium acetate & $4.6$ / $4.6$ & $13.3$ / $7.3$ & \best{$4.2$} / $3.9$ & $6.3$ / $5.3$ & $4.3$ / $4.2$ & $7.3$ / \best{$3.4$} & $3.17\times$ & $1.11\times$ \\
Fuel (benchtop) & $4.9$ / $4.9$ & $10.8$ / $7.3$ & $4.3$ / $4.1$ & $7.2$ / $5.9$ & \best{$4.1$} / $4.1$ & $5.4$ / \best{$3.5$} & $2.52\times$ & $1.15\times$ \\
Fuel (handheld) & $7.4$ / $7.4$ & $10.7$ / $6.3$ & $4.3$ / $4.1$ & $7.0$ / $5.9$ & \best{$4.1$} / $4.0$ & $5.5$ / \best{$3.6$} & $2.49\times$ & $1.74\times$ \\
\multicolumn{9}{@{}l}{High-SNR sugars} \\*
\hspace*{1em}Sucrose & $5.6$ / $5.6$ & $18.1$ / $7.0$ & $4.5$ / $4.1$ & $6.6$ / $5.3$ & \best{$4.0$} / $3.9$ & $21.6$ / \best{$3.9$} & $4.02\times$ & $1.25\times$ \\*
\hspace*{1em}Fructose & $5.7$ / $5.6$ & $17.9$ / $7.0$ & $4.3$ / $4.0$ & $6.6$ / $5.3$ & \best{$4.3$} / $4.3$ & $21.5$ / \best{$3.8$} & $4.15\times$ & $1.32\times$ \\*
\hspace*{1em}Maltose & $5.6$ / $5.6$ & $18.9$ / $7.0$ & $4.3$ / $4.0$ & $6.6$ / $5.3$ & \best{$4.0$} / $3.9$ & $21.5$ / \best{$3.9$} & $4.41\times$ & $1.31\times$ \\*
\hspace*{1em}Glucose & $5.6$ / $5.6$ & $18.0$ / $6.9$ & \best{$4.3$} / \best{$4.0$} & $6.6$ / $5.3$ & $4.3$ / $4.3$ & $22.1$ / $4.2$ & $4.20\times$ & $1.31\times$ \\
\multicolumn{9}{@{}l}{Low-SNR sugars} \\*
\hspace*{1em}Sucrose & $10.2$ / $10.1$ & $45.7$ / $10.0$ & $4.0$ / $3.0$ & $10.2$ / $6.7$ & \best{$3.0$} / \best{$3.0$} & $75.7$ / $4.4$ & $11.46\times$ & $2.55\times$ \\*
\hspace*{1em}Fructose & $10.2$ / $10.2$ & $45.9$ / $10.0$ & $3.8$ / $3.0$ & $10.3$ / $6.7$ & \best{$3.1$} / \best{$3.0$} & $75.7$ / $3.9$ & $12.19\times$ & $2.71\times$ \\*
\hspace*{1em}Maltose & $10.2$ / $10.1$ & $45.3$ / $10.1$ & $4.1$ / $3.0$ & $10.2$ / $6.7$ & \best{$3.1$} / \best{$3.0$} & $75.0$ / $3.9$ & $11.03\times$ & $2.48\times$ \\*
\hspace*{1em}Glucose & $10.2$ / $10.2$ & $46.0$ / $10.1$ & $4.0$ / $3.0$ & $10.3$ / $6.8$ & \best{$3.1$} / \best{$3.0$} & $74.7$ / $4.4$ & $11.53\times$ & $2.57\times$ \\
\bottomrule
\end{longtable}
}

{\footnotesize\setlength{\tabcolsep}{2.5pt}
\begin{longtable}{@{}L{44mm}rrrrrrrr@{}}
\caption{Peak allocated GPU memory (GiB) per target at the common feature widths, averaged over three matched splits. The last two columns give the reduction relative to raw spectra.}\label{tab:gpu-targets} \\
\toprule
Dataset, target & Raw & RamanPFN-v3 & \textbf{PCA} & \textbf{PLS} & Binning & CNN Voigt & PCA saving & PLS saving \\
\midrule
\endfirsthead
\caption[]{Continued.} \\
\toprule
Dataset, target & Raw & RamanPFN-v3 & \textbf{PCA} & \textbf{PLS} & Binning & CNN Voigt & PCA saving & PLS saving \\
\midrule
\endhead
\multicolumn{9}{@{}l}{\emph{Classification}} \\*
Alzheimer's disease (saliva) & 1.22 & 1.23 & 0.72 & 0.72 & 0.72 & 0.71 & 41\% & 41\% \\
Alzheimer's disease (serum) & 2.05 & 2.05 & 1.13 & 1.13 & 1.13 & 1.16 & 45\% & 45\% \\
Bacteria & 3.31 & 3.25 & 2.40 & 2.40 & 2.40 & 2.44 & 27\% & 27\% \\
ComFilE stroke & 2.06 & 2.06 & 1.13 & 1.13 & 1.13 & 1.16 & 45\% & 45\% \\
COVID-19 (saliva) & 2.05 & 2.05 & 1.13 & 1.13 & 1.13 & 1.05 & 45\% & 45\% \\
Hair dyes (SERS) & 1.71 & 1.71 & 0.95 & 0.95 & 0.95 & 0.98 & 44\% & 44\% \\
Locust phase (hemolymph) & 2.07 & 2.07 & 1.14 & 1.14 & 1.14 & 1.17 & 45\% & 45\% \\
Prostate cancer (serum) & 2.14 & 2.14 & 1.18 & 1.18 & 1.18 & 1.21 & 45\% & 45\% \\
\midrule
\multicolumn{9}{@{}l}{\emph{Regression}} \\*
Adenine (colloidal gold) & 0.65 & 0.47 & 0.33 & 0.33 & 0.33 & 0.35 & 49\% & 49\% \\
Adenine (solid gold) & 1.82 & 1.00 & 0.54 & 0.54 & 0.54 & 0.56 & 70\% & 70\% \\
Amino acids (glycine) & 0.41 & 0.47 & 0.28 & 0.28 & 0.28 & 0.31 & 31\% & 31\% \\
Amino acids (leucine) & 0.41 & 0.47 & 0.28 & 0.28 & 0.28 & 0.31 & 31\% & 31\% \\
Amino acids (phenylalanine) & 0.41 & 0.47 & 0.28 & 0.28 & 0.28 & 0.30 & 31\% & 31\% \\
Amino acids (tryptophan) & 0.41 & 0.47 & 0.28 & 0.28 & 0.28 & 0.31 & 31\% & 31\% \\
\multicolumn{9}{@{}l}{High-throughput biocatalysis (AXP)} \\*
\hspace*{1em}Adenosine & 0.87 & 0.56 & 0.37 & 0.37 & 0.37 & 0.35 & 57\% & 57\% \\
\hspace*{1em}ADP & 0.87 & 0.56 & 0.37 & 0.37 & 0.37 & 0.36 & 57\% & 57\% \\
\hspace*{1em}AMP & 0.87 & 0.56 & 0.37 & 0.37 & 0.37 & 0.35 & 57\% & 57\% \\
\hspace*{1em}ATP & 0.87 & 0.56 & 0.37 & 0.37 & 0.37 & 0.35 & 57\% & 57\% \\
\multicolumn{9}{@{}l}{Bioprocess analytes (Anton, 532 nm)} \\*
\hspace*{1em}Glucose & 0.74 & 0.48 & 0.35 & 0.35 & 0.35 & 0.34 & 53\% & 53\% \\
\hspace*{1em}Acetate & 0.74 & 0.48 & 0.35 & 0.35 & 0.35 & 0.34 & 53\% & 53\% \\
\hspace*{1em}Magnesium sulfate & 0.74 & 0.48 & 0.35 & 0.35 & 0.35 & 0.34 & 53\% & 53\% \\
\multicolumn{9}{@{}l}{Bioprocess analytes (Anton, 785 nm)} \\*
\hspace*{1em}Glucose & 0.74 & 0.48 & 0.35 & 0.35 & 0.35 & 0.35 & 53\% & 53\% \\
\hspace*{1em}Acetate & 0.74 & 0.48 & 0.35 & 0.35 & 0.35 & 0.35 & 53\% & 53\% \\
\hspace*{1em}Magnesium sulfate & 0.74 & 0.48 & 0.35 & 0.35 & 0.35 & 0.34 & 53\% & 53\% \\
\multicolumn{9}{@{}l}{Bioprocess analytes (Metrohm)} \\*
\hspace*{1em}Glucose & 0.98 & 0.61 & 0.39 & 0.39 & 0.39 & 0.36 & 60\% & 60\% \\
\hspace*{1em}Acetate & 0.98 & 0.61 & 0.39 & 0.39 & 0.39 & 0.37 & 60\% & 60\% \\
\hspace*{1em}Magnesium sulfate & 0.98 & 0.61 & 0.39 & 0.39 & 0.39 & 0.36 & 60\% & 60\% \\
\multicolumn{9}{@{}l}{Bioprocess analytes (Mettler Toledo)} \\*
\hspace*{1em}Glucose & 0.75 & 0.49 & 0.35 & 0.35 & 0.35 & 0.36 & 53\% & 53\% \\
\hspace*{1em}Acetate & 0.75 & 0.49 & 0.35 & 0.35 & 0.35 & 0.36 & 53\% & 53\% \\
\hspace*{1em}Magnesium sulfate & 0.75 & 0.49 & 0.35 & 0.35 & 0.35 & 0.37 & 53\% & 53\% \\
\multicolumn{9}{@{}l}{Bioprocess analytes (tec5)} \\*
\hspace*{1em}Glucose & 0.97 & 0.60 & 0.39 & 0.39 & 0.39 & 0.41 & 60\% & 60\% \\
\hspace*{1em}Acetate & 0.97 & 0.60 & 0.39 & 0.39 & 0.39 & 0.42 & 60\% & 60\% \\
\hspace*{1em}Magnesium sulfate & 0.97 & 0.60 & 0.39 & 0.39 & 0.39 & 0.42 & 60\% & 60\% \\
\multicolumn{9}{@{}l}{Bioprocess analytes (Timegate)} \\*
\hspace*{1em}Glucose & 0.48 & 0.47 & 0.30 & 0.30 & 0.30 & 0.32 & 38\% & 38\% \\
\hspace*{1em}Acetate & 0.48 & 0.47 & 0.30 & 0.30 & 0.30 & 0.32 & 38\% & 38\% \\
\hspace*{1em}Magnesium sulfate & 0.48 & 0.47 & 0.30 & 0.30 & 0.30 & 0.32 & 38\% & 38\% \\
\multicolumn{9}{@{}l}{Bioprocess analytes (Tornado)} \\*
\hspace*{1em}Glucose & 0.95 & 0.59 & 0.39 & 0.39 & 0.39 & 0.37 & 59\% & 59\% \\
\hspace*{1em}Acetate & 0.95 & 0.59 & 0.39 & 0.39 & 0.39 & 0.37 & 59\% & 59\% \\
\hspace*{1em}Magnesium sulfate & 0.95 & 0.59 & 0.39 & 0.39 & 0.39 & 0.37 & 59\% & 59\% \\
\multicolumn{9}{@{}l}{Bioprocess substrates} \\*
\hspace*{1em}Phosphate & 4.89 & 2.36 & 1.09 & 1.09 & 1.09 & 1.12 & 78\% & 78\% \\
\hspace*{1em}Sulfate & 4.89 & 2.36 & 1.09 & 1.09 & 1.09 & 1.12 & 78\% & 78\% \\
\multicolumn{9}{@{}l}{ChEMBL molecules} \\*
\hspace*{1em}Energy gap & 9.10 & 4.89 & 3.69 & 3.69 & 3.69 & 3.72 & 59\% & 59\% \\
\hspace*{1em}HOMO energy & 9.10 & 4.89 & 3.69 & 3.69 & 3.69 & 3.72 & 59\% & 59\% \\
\hspace*{1em}LUMO energy & 9.10 & 4.89 & 3.69 & 3.69 & 3.69 & 3.72 & 59\% & 59\% \\
\hspace*{1em}Isotropic polarizability & 9.10 & 4.89 & 3.69 & 3.69 & 3.69 & 3.72 & 59\% & 59\% \\
\hspace*{1em}Heat capacity & 9.10 & 4.89 & 3.69 & 3.69 & 3.69 & 3.72 & 59\% & 59\% \\
\hspace*{1em}Total dipole moment & 9.10 & 4.89 & 3.69 & 3.69 & 3.69 & 3.72 & 59\% & 59\% \\
\textit{E. coli} fermentation (acetate) & 0.95 & 0.59 & 0.39 & 0.38 & 0.39 & 0.36 & 59\% & 59\% \\
\multicolumn{9}{@{}l}{\textit{E. coli} metabolites} \\*
\hspace*{1em}Glucose & 4.35 & 2.01 & 0.93 & 0.93 & 0.93 & 0.79 & 79\% & 79\% \\
\hspace*{1em}Sodium acetate & 4.35 & 2.01 & 0.93 & 0.93 & 0.93 & 0.79 & 79\% & 79\% \\
\multicolumn{9}{@{}l}{\textit{E. coli} metabolites (Dig4Bio)} \\*
\hspace*{1em}Glucose & 0.95 & 0.59 & 0.39 & 0.39 & 0.39 & 0.36 & 59\% & 59\% \\
\hspace*{1em}Sodium acetate & 0.95 & 0.59 & 0.39 & 0.39 & 0.39 & 0.36 & 59\% & 59\% \\
\hspace*{1em}Magnesium acetate & 0.95 & 0.59 & 0.39 & 0.39 & 0.39 & 0.36 & 59\% & 59\% \\
Fuel (benchtop) & 0.57 & 0.47 & 0.31 & 0.31 & 0.31 & 0.32 & 45\% & 45\% \\
Fuel (handheld) & 0.57 & 0.47 & 0.31 & 0.31 & 0.31 & 0.33 & 45\% & 45\% \\
\multicolumn{9}{@{}l}{High-SNR sugars} \\*
\hspace*{1em}Sucrose & 4.44 & 2.13 & 0.95 & 0.95 & 0.95 & 0.87 & 79\% & 79\% \\
\hspace*{1em}Fructose & 4.44 & 2.13 & 0.95 & 0.95 & 0.95 & 0.87 & 79\% & 79\% \\
\hspace*{1em}Maltose & 4.44 & 2.13 & 0.95 & 0.95 & 0.95 & 0.82 & 79\% & 79\% \\
\hspace*{1em}Glucose & 4.44 & 2.13 & 0.95 & 0.95 & 0.95 & 0.84 & 79\% & 79\% \\
\multicolumn{9}{@{}l}{Low-SNR sugars} \\*
\hspace*{1em}Sucrose & 4.92 & 2.37 & 1.10 & 1.10 & 1.10 & 1.05 & 78\% & 78\% \\
\hspace*{1em}Fructose & 4.92 & 2.37 & 1.10 & 1.10 & 1.10 & 1.11 & 78\% & 78\% \\
\hspace*{1em}Maltose & 4.92 & 2.37 & 1.10 & 1.10 & 1.10 & 1.13 & 78\% & 78\% \\
\hspace*{1em}Glucose & 4.92 & 2.37 & 1.10 & 1.10 & 1.10 & 1.09 & 78\% & 78\% \\
\bottomrule
\end{longtable}
}

\subsection{Results at the Best Observed Widths}\label{app:optimal-width}
Tables~\ref{tab:journal-v3-classification} and~\ref{tab:journal-v3-regression} report the best result observed for each method across the tested widths. For each compression method, we choose one width per dataset among those with complete results for every target. Candidate widths are smaller than the summed width of the four RamanPFN-v3 views. The chosen width maximizes mean accuracy for classification and minimizes the mean RMSE ratio to RamanPFN-v3 across targets for regression, with ties resolved in favour of the smaller width. The same test scores guide the choice and provide the reported values, so these results are exploratory.

When the better projection is also chosen in this way, PCA is preferred on 16 of the 23 regression datasets. The resulting configuration has both lower RMSE and lower time than RamanPFN-v3 on 37 of the 55 targets.

\begin{table}[H]
\centering
\linespread{1.04}\fontsize{9}{12}\selectfont
\setlength{\tabcolsep}{2.5pt}
\renewcommand{\arraystretch}{0.95}
\caption{TabPFN-3 classification results for 8 datasets and 8 targets. Each compression method uses the tested feature width that maximizes mean accuracy across the dataset's targets. Accuracy and macro-F1 are percentages. Width selection is retrospective. Raw spectra and RamanPFN-v3 show their recorded feature counts, summed across the four views for RamanPFN-v3. Scores show mean $\pm$ sample SD across three matched splits. Bold marks the best unrounded mean for each target and metric.}\label{tab:journal-v3-classification}
\begin{tabular}{@{}L{28mm}L{44mm}r>{\raggedleft\arraybackslash}p{28mm}>{\raggedleft\arraybackslash}p{28mm}@{}}
\toprule
Dataset, target & Method & \shortstack[r]{Best\\width} & Accuracy (\%) & Macro-F1 (\%) \\
\midrule
\multirow[t]{6}{=}{\raggedright Alzheimer's disease (saliva), 2 classes} & Raw spectra & 885 & $98.99\pm0.5$ & $98.59\pm0.72$ \\*
 & RamanPFN-v3~\citep{ramanpfnv3} & 864 & $98.41\pm0.25$ & $97.81\pm0.4$ \\*
 & \textbf{CompactRaman--PCA (Ours)} & 24 & \best{$99.86\pm0.25$} & \best{$99.8\pm0.35$} \\*
 & \textbf{CompactRaman--PLS (Ours)} & 8 & $98.41\pm0.25$ & $97.83\pm0.34$ \\*
 & Contiguous binning & 184 & $99.71\pm0.25$ & $99.61\pm0.34$ \\*
 & CNN pseudo-Voigt & 24 & $95.8\pm1.8$ & $94.31\pm2.3$ \\
\addlinespace[2pt]
\multirow[t]{6}{=}{\raggedright Alzheimer's disease (serum), 3 classes} & Raw spectra & 724 & $98.39\pm0.39$ & $98.41\pm0.35$ \\*
 & RamanPFN-v3~\citep{ramanpfnv3} & 828 & $99.8\pm0.085$ & $99.8\pm0.073$ \\*
 & \textbf{CompactRaman--PCA (Ours)} & 24 & \best{$99.85\pm0$} & $99.84\pm0.0081$ \\*
 & \textbf{CompactRaman--PLS (Ours)} & 48 & $99.02\pm0.37$ & $99.04\pm0.37$ \\*
 & Contiguous binning & 184 & \best{$99.85\pm0.15$} & \best{$99.86\pm0.14$} \\*
 & CNN pseudo-Voigt & 96 & $99.56\pm0.39$ & $99.55\pm0.38$ \\
\addlinespace[2pt]
\multirow[t]{6}{=}{\raggedright Bacteria, 30 classes} & Raw spectra & 1000 & $84.69\pm0.29$ & $84.69\pm0.38$ \\*
 & RamanPFN-v3~\citep{ramanpfnv3} & 852 & $95\pm0.19$ & $95.02\pm0.21$ \\*
 & \textbf{CompactRaman--PCA (Ours)} & 96 & $95.08\pm0.11$ & $95.13\pm0.12$ \\*
 & \textbf{CompactRaman--PLS (Ours)} & 48 & \best{$95.82\pm0.13$} & \best{$95.87\pm0.11$} \\*
 & Contiguous binning & 96 & $94.45\pm0.042$ & $94.47\pm0.056$ \\*
 & CNN pseudo-Voigt & 48 & $92.42\pm0.62$ & $92.36\pm0.64$ \\
\addlinespace[2pt]
\multirow[t]{6}{=}{\raggedright ComFilE stroke, 2 classes} & Raw spectra & 724 & $99.83\pm0.19$ & $99.83\pm0.19$ \\*
 & RamanPFN-v3~\citep{ramanpfnv3} & 828 & $99.88\pm0.12$ & $99.88\pm0.12$ \\*
 & \textbf{CompactRaman--PCA (Ours)} & 24 & \best{$99.92\pm0.072$} & $99.92\pm0.072$ \\*
 & \textbf{CompactRaman--PLS (Ours)} & 24 & \best{$99.92\pm0.072$} & \best{$99.92\pm0.072$} \\*
 & Contiguous binning & 96 & \best{$99.92\pm0.072$} & \best{$99.92\pm0.072$} \\*
 & CNN pseudo-Voigt & 24 & $99.75\pm0.25$ & $99.75\pm0.25$ \\
\addlinespace[2pt]
\multirow[t]{6}{=}{\raggedright COVID-19 (saliva), 3 classes} & Raw spectra & 885 & $97.47\pm1.5$ & $97.4\pm1.5$ \\*
 & RamanPFN-v3~\citep{ramanpfnv3} & 864 & $96.53\pm2.2$ & $96.42\pm2.3$ \\*
 & \textbf{CompactRaman--PCA (Ours)} & 24 & \best{$99.2\pm0.2$} & \best{$99.18\pm0.21$} \\*
 & \textbf{CompactRaman--PLS (Ours)} & 24 & $97.4\pm0.6$ & $97.31\pm0.6$ \\*
 & Contiguous binning & 96 & $98.4\pm0.2$ & $98.34\pm0.23$ \\*
 & CNN pseudo-Voigt & 24 & $88.47\pm1.6$ & $88.25\pm1.6$ \\
\addlinespace[2pt]
\multirow[t]{6}{=}{\raggedright Hair dyes (SERS), 4 classes} & Raw spectra & 1340 & \best{$100\pm0$} & \best{$100\pm0$} \\*
 & RamanPFN-v3~\citep{ramanpfnv3} & 864 & \best{$100\pm0$} & \best{$100\pm0$} \\*
 & \textbf{CompactRaman--PCA (Ours)} & 8 & \best{$100\pm0$} & \best{$100\pm0$} \\*
 & \textbf{CompactRaman--PLS (Ours)} & 8 & \best{$100\pm0$} & \best{$100\pm0$} \\*
 & Contiguous binning & 24 & \best{$100\pm0$} & \best{$100\pm0$} \\*
 & CNN pseudo-Voigt & 8 & $99.9\pm0.17$ & $99.93\pm0.12$ \\
\addlinespace[2pt]
\multirow[t]{6}{=}{\raggedright Locust phase (hemolymph), 2 classes} & Raw spectra & 855 & \best{$99.97\pm0.058$} & \best{$99.97\pm0.058$} \\*
 & RamanPFN-v3~\citep{ramanpfnv3} & 832 & \best{$99.97\pm0.058$} & \best{$99.97\pm0.058$} \\*
 & \textbf{CompactRaman--PCA (Ours)} & 8 & \best{$99.97\pm0.058$} & \best{$99.97\pm0.058$} \\*
 & \textbf{CompactRaman--PLS (Ours)} & 8 & \best{$99.97\pm0.058$} & \best{$99.97\pm0.058$} \\*
 & Contiguous binning & 24 & \best{$99.97\pm0.058$} & \best{$99.97\pm0.058$} \\*
 & CNN pseudo-Voigt & 8 & \best{$99.97\pm0.058$} & $99.97\pm0.058$ \\
\addlinespace[2pt]
\multirow[t]{6}{=}{\raggedright Prostate cancer (serum), 3 classes} & Raw spectra & 725 & $99.79\pm0.17$ & $99.8\pm0.16$ \\*
 & RamanPFN-v3~\citep{ramanpfnv3} & 828 & $99.89\pm0.023$ & $99.89\pm0.021$ \\*
 & \textbf{CompactRaman--PCA (Ours)} & 48 & $99.85\pm0.023$ & $99.85\pm0.032$ \\*
 & \textbf{CompactRaman--PLS (Ours)} & 48 & $99.84\pm0.069$ & $99.84\pm0.065$ \\*
 & Contiguous binning & 96 & \best{$99.96\pm0.069$} & \best{$99.96\pm0.071$} \\*
 & CNN pseudo-Voigt & 96 & $99.74\pm0.061$ & $99.72\pm0.073$ \\
\addlinespace[2pt]
\bottomrule
\end{tabular}
\end{table}
{\linespread{1.04}\fontsize{9}{12}\selectfont
\setlength{\tabcolsep}{2.5pt}
\renewcommand{\arraystretch}{0.95}
\begin{longtable}{@{}L{36mm}L{44mm}r>{\raggedleft\arraybackslash}p{29mm}>{\raggedleft\arraybackslash}p{29mm}@{}}
\caption{TabPFN-3 regression results for 23 datasets and 55 targets. Each compression method uses the tested feature width that minimizes the dataset's average RMSE ratio to RamanPFN-v3. RMSE and MAE are in response units. Width selection is retrospective. Raw spectra and RamanPFN-v3 show their recorded feature counts, summed across the four views for RamanPFN-v3. Scores show mean $\pm$ sample SD across three matched splits. Bold marks the best unrounded mean for each target and metric.}\label{tab:journal-v3-regression} \\
\toprule
Dataset, target & Method & \shortstack[r]{Best\\width} & RMSE & MAE \\
\midrule
\endfirsthead
\caption[]{Continued.} \\
\toprule
Dataset, target & Method & \shortstack[r]{Best\\width} & RMSE & MAE \\
\midrule
\endhead
\multirow[t]{6}{=}{\raggedright Adenine (colloidal gold)} & Raw spectra & 534 & $0.0864\pm0.0085$ & $0.06249\pm0.0014$ \\*
 & RamanPFN-v3~\citep{ramanpfnv3} & 816 & \best{$0.06314\pm0.0088$} & \best{$0.04441\pm0.0064$} \\*
 & \textbf{CompactRaman--PCA (Ours)} & 8 & $0.07111\pm0.0084$ & $0.05409\pm0.0065$ \\*
 & \textbf{CompactRaman--PLS (Ours)} & 8 & $0.07086\pm0.0039$ & $0.05508\pm0.0043$ \\*
 & Contiguous binning & 184 & $0.07946\pm0.0078$ & $0.05846\pm0.0055$ \\*
 & CNN pseudo-Voigt & 24 & $0.08007\pm0.013$ & $0.05399\pm0.0051$ \\
\addlinespace[2pt]
\multirow[t]{6}{=}{\raggedright Adenine (solid gold)} & Raw spectra & 534 & $0.8033\pm0.018$ & $0.6031\pm0.03$ \\*
 & RamanPFN-v3~\citep{ramanpfnv3} & 816 & \best{$0.6312\pm0.062$} & \best{$0.4508\pm0.033$} \\*
 & \textbf{CompactRaman--PCA (Ours)} & 24 & $0.6982\pm0.023$ & $0.515\pm0.0088$ \\*
 & \textbf{CompactRaman--PLS (Ours)} & 8 & $0.7345\pm0.05$ & $0.5453\pm0.038$ \\*
 & Contiguous binning & 96 & $0.7837\pm0.016$ & $0.5863\pm0.031$ \\*
 & CNN pseudo-Voigt & 368 & $0.794\pm0.026$ & $0.584\pm0.0065$ \\
\addlinespace[2pt]
\multirow[t]{6}{=}{\raggedright Amino acids (glycine)} & Raw spectra & 1024 & $0.8349\pm0.042$ & $0.6337\pm0.051$ \\*
 & RamanPFN-v3~\citep{ramanpfnv3} & 864 & $0.8686\pm0.09$ & $0.6573\pm0.097$ \\*
 & \textbf{CompactRaman--PCA (Ours)} & 24 & $0.8362\pm0.055$ & $0.6313\pm0.046$ \\*
 & \textbf{CompactRaman--PLS (Ours)} & 8 & $0.9188\pm0.065$ & $0.6991\pm0.054$ \\*
 & Contiguous binning & 96 & \best{$0.8234\pm0.051$} & \best{$0.6226\pm0.054$} \\*
 & CNN pseudo-Voigt & 184 & $0.8632\pm0.055$ & $0.645\pm0.056$ \\
\addlinespace[2pt]
\multirow[t]{6}{=}{\raggedright Amino acids (leucine)} & Raw spectra & 1024 & $0.8596\pm0.075$ & $0.6741\pm0.062$ \\*
 & RamanPFN-v3~\citep{ramanpfnv3} & 864 & $0.8551\pm0.082$ & $0.6793\pm0.075$ \\*
 & \textbf{CompactRaman--PCA (Ours)} & 24 & $0.8508\pm0.08$ & \best{$0.6646\pm0.065$} \\*
 & \textbf{CompactRaman--PLS (Ours)} & 8 & $0.8922\pm0.1$ & $0.718\pm0.097$ \\*
 & Contiguous binning & 368 & \best{$0.8502\pm0.062$} & $0.6668\pm0.048$ \\*
 & CNN pseudo-Voigt & 24 & $0.8598\pm0.082$ & $0.6745\pm0.066$ \\
\addlinespace[2pt]
\multirow[t]{6}{=}{\raggedright Amino acids (phenylalanine)} & Raw spectra & 1024 & $0.8642\pm0.029$ & $0.7153\pm0.023$ \\*
 & RamanPFN-v3~\citep{ramanpfnv3} & 864 & $0.8563\pm0.024$ & $0.7084\pm0.034$ \\*
 & \textbf{CompactRaman--PCA (Ours)} & 48 & $0.8585\pm0.015$ & $0.7077\pm0.0098$ \\*
 & \textbf{CompactRaman--PLS (Ours)} & 48 & \best{$0.8554\pm0.033$} & \best{$0.7065\pm0.022$} \\*
 & Contiguous binning & 48 & $0.8614\pm0.03$ & $0.7127\pm0.028$ \\*
 & CNN pseudo-Voigt & 8 & $0.8557\pm0.02$ & $0.7083\pm0.019$ \\
\addlinespace[2pt]
\multirow[t]{6}{=}{\raggedright Amino acids (tryptophan)} & Raw spectra & 1024 & $0.8042\pm0.0082$ & $0.6326\pm0.038$ \\*
 & RamanPFN-v3~\citep{ramanpfnv3} & 864 & $0.8575\pm0.026$ & $0.6416\pm0.0026$ \\*
 & \textbf{CompactRaman--PCA (Ours)} & 8 & \best{$0.7673\pm0.03$} & $0.6009\pm0.047$ \\*
 & \textbf{CompactRaman--PLS (Ours)} & 8 & $0.7709\pm0.017$ & \best{$0.5485\pm0.016$} \\*
 & Contiguous binning & 96 & $0.7958\pm0.019$ & $0.6283\pm0.041$ \\*
 & CNN pseudo-Voigt & 184 & $0.803\pm0.018$ & $0.63\pm0.032$ \\
\addlinespace[2pt]
\multirow[t]{6}{=}{\raggedright Biocatalysis (AXP), Adenosine} & Raw spectra & 2048 & $1.013\pm0.03$ & $0.8076\pm0.019$ \\*
 & RamanPFN-v3~\citep{ramanpfnv3} & 864 & $0.7549\pm0.15$ & $0.5941\pm0.11$ \\*
 & \textbf{CompactRaman--PCA (Ours)} & 48 & \best{$0.6162\pm0.077$} & \best{$0.4823\pm0.05$} \\*
 & \textbf{CompactRaman--PLS (Ours)} & 96 & $0.7085\pm0.064$ & $0.5422\pm0.039$ \\*
 & Contiguous binning & 368 & $0.9472\pm0.068$ & $0.7622\pm0.047$ \\*
 & CNN pseudo-Voigt & 368 & $1.353\pm0.023$ & $1.17\pm0.02$ \\
\addlinespace[2pt]
\multirow[t]{6}{=}{\raggedright Biocatalysis (AXP), ADP} & Raw spectra & 2048 & $1.199\pm0.092$ & $1.021\pm0.095$ \\*
 & RamanPFN-v3~\citep{ramanpfnv3} & 864 & \best{$0.7054\pm0.064$} & $0.5417\pm0.033$ \\*
 & \textbf{CompactRaman--PCA (Ours)} & 48 & $0.8219\pm0.095$ & $0.5778\pm0.076$ \\*
 & \textbf{CompactRaman--PLS (Ours)} & 96 & $0.7484\pm0.15$ & \best{$0.5361\pm0.077$} \\*
 & Contiguous binning & 368 & $1.118\pm0.061$ & $0.956\pm0.076$ \\*
 & CNN pseudo-Voigt & 368 & $1.442\pm0.076$ & $1.253\pm0.1$ \\
\addlinespace[2pt]
\multirow[t]{6}{=}{\raggedright Biocatalysis (AXP), AMP} & Raw spectra & 2048 & $0.8955\pm0.12$ & $0.7151\pm0.13$ \\*
 & RamanPFN-v3~\citep{ramanpfnv3} & 864 & \best{$0.689\pm0.043$} & \best{$0.4575\pm0.052$} \\*
 & \textbf{CompactRaman--PCA (Ours)} & 48 & $0.7512\pm0.023$ & $0.5389\pm0.038$ \\*
 & \textbf{CompactRaman--PLS (Ours)} & 96 & $0.7473\pm0.13$ & $0.5012\pm0.064$ \\*
 & Contiguous binning & 368 & $0.7853\pm0.09$ & $0.5674\pm0.089$ \\*
 & CNN pseudo-Voigt & 368 & $1.472\pm0.064$ & $1.263\pm0.059$ \\
\addlinespace[2pt]
\multirow[t]{6}{=}{\raggedright Biocatalysis (AXP), ATP} & Raw spectra & 2048 & $0.7968\pm0.083$ & $0.6286\pm0.073$ \\*
 & RamanPFN-v3~\citep{ramanpfnv3} & 864 & $0.7943\pm0.069$ & $0.6231\pm0.051$ \\*
 & \textbf{CompactRaman--PCA (Ours)} & 48 & $0.6037\pm0.18$ & $0.4137\pm0.092$ \\*
 & \textbf{CompactRaman--PLS (Ours)} & 96 & \best{$0.5915\pm0.13$} & \best{$0.3915\pm0.045$} \\*
 & Contiguous binning & 368 & $0.8337\pm0.059$ & $0.6427\pm0.036$ \\*
 & CNN pseudo-Voigt & 368 & $1.396\pm0.098$ & $1.198\pm0.12$ \\
\addlinespace[2pt]
\multirow[t]{6}{=}{\raggedright Bioprocess (Anton, 532 nm), Glucose} & Raw spectra & 1601 & $0.7607\pm0.52$ & $0.2386\pm0.16$ \\*
 & RamanPFN-v3~\citep{ramanpfnv3} & 840 & $0.5374\pm0.16$ & $0.1993\pm0.077$ \\*
 & \textbf{CompactRaman--PCA (Ours)} & 96 & \best{$0.3063\pm0.31$} & \best{$0.08113\pm0.062$} \\*
 & \textbf{CompactRaman--PLS (Ours)} & 8 & $0.556\pm0.57$ & $0.1747\pm0.17$ \\*
 & Contiguous binning & 24 & $0.5161\pm0.41$ & $0.1322\pm0.093$ \\*
 & CNN pseudo-Voigt & 184 & $0.4557\pm0.41$ & $0.1701\pm0.12$ \\
\addlinespace[2pt]
\multirow[t]{6}{=}{\raggedright Bioprocess (Anton, 532 nm), Acetate} & Raw spectra & 1601 & $0.0772\pm0.022$ & $0.02813\pm0.0037$ \\*
 & RamanPFN-v3~\citep{ramanpfnv3} & 840 & \best{$0.02797\pm0.011$} & \best{$0.01172\pm0.0038$} \\*
 & \textbf{CompactRaman--PCA (Ours)} & 96 & $0.05759\pm0.043$ & $0.01854\pm0.011$ \\*
 & \textbf{CompactRaman--PLS (Ours)} & 8 & $0.297\pm0.059$ & $0.1381\pm0.024$ \\*
 & Contiguous binning & 24 & $0.06276\pm0.026$ & $0.01675\pm0.0072$ \\*
 & CNN pseudo-Voigt & 184 & $0.1311\pm0.037$ & $0.06141\pm0.027$ \\
\addlinespace[2pt]
\multirow[t]{6}{=}{\raggedright Bioprocess (Anton, 532 nm), Magnesium sulfate} & Raw spectra & 1601 & $0.04937\pm0.013$ & $0.02091\pm0.0046$ \\*
 & RamanPFN-v3~\citep{ramanpfnv3} & 840 & $0.04283\pm0.012$ & $0.01551\pm0.0044$ \\*
 & \textbf{CompactRaman--PCA (Ours)} & 96 & $0.02314\pm0.006$ & $0.01115\pm0.002$ \\*
 & \textbf{CompactRaman--PLS (Ours)} & 8 & $0.02338\pm0.0093$ & $0.01237\pm0.0035$ \\*
 & Contiguous binning & 24 & \best{$0.02035\pm0.01$} & \best{$0.009895\pm0.0041$} \\*
 & CNN pseudo-Voigt & 184 & $0.2572\pm0.099$ & $0.1316\pm0.082$ \\
\addlinespace[2pt]
\multirow[t]{6}{=}{\raggedright Bioprocess (Anton, 785 nm), Glucose} & Raw spectra & 1001 & $0.08227\pm0.022$ & $0.04613\pm0.004$ \\*
 & RamanPFN-v3~\citep{ramanpfnv3} & 852 & $0.3135\pm0.014$ & $0.1336\pm0.0088$ \\*
 & \textbf{CompactRaman--PCA (Ours)} & 24 & $0.05681\pm0.0066$ & \best{$0.03101\pm0.0019$} \\*
 & \textbf{CompactRaman--PLS (Ours)} & 96 & $1.568\pm0.25$ & $0.5988\pm0.026$ \\*
 & Contiguous binning & 24 & \best{$0.04992\pm0.012$} & $0.03124\pm0.0076$ \\*
 & CNN pseudo-Voigt & 184 & $0.9786\pm0.13$ & $0.4396\pm0.041$ \\
\addlinespace[2pt]
\multirow[t]{6}{=}{\raggedright Bioprocess (Anton, 785 nm), Acetate} & Raw spectra & 1001 & $0.03217\pm0.004$ & $0.0187\pm0.0021$ \\*
 & RamanPFN-v3~\citep{ramanpfnv3} & 852 & $0.08937\pm0.018$ & $0.03877\pm0.0017$ \\*
 & \textbf{CompactRaman--PCA (Ours)} & 24 & $0.03732\pm0.0055$ & $0.01053\pm0.0012$ \\*
 & \textbf{CompactRaman--PLS (Ours)} & 96 & $0.2209\pm0.035$ & $0.1111\pm0.03$ \\*
 & Contiguous binning & 24 & \best{$0.01343\pm0.0093$} & \best{$0.004343\pm0.0019$} \\*
 & CNN pseudo-Voigt & 184 & $0.1685\pm0.041$ & $0.07601\pm0.017$ \\
\addlinespace[2pt]
\multirow[t]{6}{=}{\raggedright Bioprocess (Anton, 785 nm), Magnesium sulfate} & Raw spectra & 1001 & $0.04285\pm0.013$ & $0.01874\pm0.003$ \\*
 & RamanPFN-v3~\citep{ramanpfnv3} & 852 & $0.04126\pm0.02$ & $0.02072\pm0.0062$ \\*
 & \textbf{CompactRaman--PCA (Ours)} & 24 & \best{$0.01573\pm0.0028$} & \best{$0.00827\pm0.0015$} \\*
 & \textbf{CompactRaman--PLS (Ours)} & 96 & $0.3146\pm0.23$ & $0.1347\pm0.12$ \\*
 & Contiguous binning & 24 & $0.0224\pm0.011$ & $0.01025\pm0.0028$ \\*
 & CNN pseudo-Voigt & 184 & $0.1791\pm0.047$ & $0.06649\pm0.0099$ \\
\addlinespace[2pt]
\multirow[t]{6}{=}{\raggedright Bioprocess (Metrohm), Glucose} & Raw spectra & 1875 & $0.2334\pm0.13$ & $0.1094\pm0.045$ \\*
 & RamanPFN-v3~\citep{ramanpfnv3} & 852 & \best{$0.06987\pm0.029$} & $0.03392\pm0.01$ \\*
 & \textbf{CompactRaman--PCA (Ours)} & 8 & $0.07392\pm0.064$ & \best{$0.02655\pm0.018$} \\*
 & \textbf{CompactRaman--PLS (Ours)} & 8 & $0.08888\pm0.09$ & $0.03131\pm0.022$ \\*
 & Contiguous binning & 184 & $0.1686\pm0.053$ & $0.07154\pm0.018$ \\*
 & CNN pseudo-Voigt & 24 & $0.4539\pm0.3$ & $0.1479\pm0.086$ \\
\addlinespace[2pt]
\multirow[t]{6}{=}{\raggedright Bioprocess (Metrohm), Acetate} & Raw spectra & 1875 & $0.02513\pm0.01$ & $0.0109\pm0.0032$ \\*
 & RamanPFN-v3~\citep{ramanpfnv3} & 852 & $0.008682\pm0.0011$ & $0.004736\pm0.00065$ \\*
 & \textbf{CompactRaman--PCA (Ours)} & 8 & \best{$0.004937\pm0.0014$} & \best{$0.00284\pm0.0004$} \\*
 & \textbf{CompactRaman--PLS (Ours)} & 8 & $0.02019\pm0.016$ & $0.006202\pm0.002$ \\*
 & Contiguous binning & 184 & $0.01101\pm0.0032$ & $0.004644\pm0.00045$ \\*
 & CNN pseudo-Voigt & 24 & $0.2858\pm0.086$ & $0.1183\pm0.044$ \\
\addlinespace[2pt]
\multirow[t]{6}{=}{\raggedright Bioprocess (Metrohm), Magnesium sulfate} & Raw spectra & 1875 & $0.01606\pm0.0062$ & $0.006827\pm0.0017$ \\*
 & RamanPFN-v3~\citep{ramanpfnv3} & 852 & $0.009777\pm0.0028$ & $0.005499\pm0.0013$ \\*
 & \textbf{CompactRaman--PCA (Ours)} & 8 & \best{$0.006257\pm0.0026$} & \best{$0.003266\pm0.0011$} \\*
 & \textbf{CompactRaman--PLS (Ours)} & 8 & $0.007324\pm0.0038$ & $0.003574\pm0.0012$ \\*
 & Contiguous binning & 184 & $0.01252\pm0.0062$ & $0.005884\pm0.0017$ \\*
 & CNN pseudo-Voigt & 24 & $0.01049\pm0.0022$ & $0.006099\pm0.0015$ \\
\addlinespace[2pt]
\multirow[t]{6}{=}{\raggedright Bioprocess (Mettler Toledo), Glucose} & Raw spectra & 2901 & $0.07154\pm0.038$ & $0.03334\pm0.012$ \\*
 & RamanPFN-v3~\citep{ramanpfnv3} & 864 & $0.1008\pm0.055$ & $0.03418\pm0.011$ \\*
 & \textbf{CompactRaman--PCA (Ours)} & 8 & $0.04757\pm0.03$ & $0.02286\pm0.0085$ \\*
 & \textbf{CompactRaman--PLS (Ours)} & 8 & \best{$0.03285\pm0.0099$} & \best{$0.01622\pm0.0041$} \\*
 & Contiguous binning & 368 & $0.07273\pm0.039$ & $0.03011\pm0.011$ \\*
 & CNN pseudo-Voigt & 184 & $0.3258\pm0.28$ & $0.07512\pm0.055$ \\
\addlinespace[2pt]
\multirow[t]{6}{=}{\raggedright Bioprocess (Mettler Toledo), Acetate} & Raw spectra & 2901 & $0.02901\pm0.023$ & $0.007048\pm0.0044$ \\*
 & RamanPFN-v3~\citep{ramanpfnv3} & 864 & $0.03554\pm0.03$ & $0.007549\pm0.0059$ \\*
 & \textbf{CompactRaman--PCA (Ours)} & 8 & $0.06261\pm0.055$ & $0.01151\pm0.01$ \\*
 & \textbf{CompactRaman--PLS (Ours)} & 8 & \best{$0.02103\pm0.019$} & \best{$0.00508\pm0.0038$} \\*
 & Contiguous binning & 368 & $0.02313\pm0.017$ & $0.005929\pm0.003$ \\*
 & CNN pseudo-Voigt & 184 & $0.07887\pm0.055$ & $0.02237\pm0.019$ \\
\addlinespace[2pt]
\multirow[t]{6}{=}{\raggedright Bioprocess (Mettler Toledo), Magnesium sulfate} & Raw spectra & 2901 & $0.03836\pm0.044$ & $0.009611\pm0.0068$ \\*
 & RamanPFN-v3~\citep{ramanpfnv3} & 864 & \best{$0.01824\pm0.021$} & \best{$0.006627\pm0.0046$} \\*
 & \textbf{CompactRaman--PCA (Ours)} & 8 & $0.03979\pm0.043$ & $0.009564\pm0.008$ \\*
 & \textbf{CompactRaman--PLS (Ours)} & 8 & $0.03752\pm0.046$ & $0.008787\pm0.0076$ \\*
 & Contiguous binning & 368 & $0.03525\pm0.03$ & $0.008531\pm0.0045$ \\*
 & CNN pseudo-Voigt & 184 & $0.03909\pm0.05$ & $0.01073\pm0.0098$ \\
\addlinespace[2pt]
\multirow[t]{6}{=}{\raggedright Bioprocess (tec5), Glucose} & Raw spectra & 2911 & $0.03068\pm0.0036$ & $0.01736\pm0.0012$ \\*
 & RamanPFN-v3~\citep{ramanpfnv3} & 864 & $0.0328\pm0.008$ & $0.0155\pm0.0014$ \\*
 & \textbf{CompactRaman--PCA (Ours)} & 24 & \best{$0.02088\pm0.003$} & \best{$0.0123\pm0.00092$} \\*
 & \textbf{CompactRaman--PLS (Ours)} & 96 & $0.02119\pm0.0057$ & $0.01289\pm0.0021$ \\*
 & Contiguous binning & 184 & $0.02307\pm0.0053$ & $0.01467\pm0.0021$ \\*
 & CNN pseudo-Voigt & 24 & $0.04205\pm0.012$ & $0.01934\pm0.0038$ \\
\addlinespace[2pt]
\multirow[t]{6}{=}{\raggedright Bioprocess (tec5), Acetate} & Raw spectra & 2911 & \best{$0.00864\pm0.0029$} & $0.004222\pm0.0013$ \\*
 & RamanPFN-v3~\citep{ramanpfnv3} & 864 & $0.0111\pm0.0033$ & $0.004258\pm0.0013$ \\*
 & \textbf{CompactRaman--PCA (Ours)} & 24 & $0.01104\pm0.0023$ & $0.004193\pm0.0016$ \\*
 & \textbf{CompactRaman--PLS (Ours)} & 96 & $0.01125\pm0.0045$ & $0.004453\pm0.0016$ \\*
 & Contiguous binning & 184 & $0.009285\pm0.003$ & \best{$0.003789\pm0.00095$} \\*
 & CNN pseudo-Voigt & 24 & $0.07231\pm0.028$ & $0.01601\pm0.0046$ \\
\addlinespace[2pt]
\multirow[t]{6}{=}{\raggedright Bioprocess (tec5), Magnesium sulfate} & Raw spectra & 2911 & $0.007753\pm0.0017$ & $0.00472\pm0.0006$ \\*
 & RamanPFN-v3~\citep{ramanpfnv3} & 864 & $0.007854\pm0.0013$ & $0.004552\pm0.00093$ \\*
 & \textbf{CompactRaman--PCA (Ours)} & 24 & $0.00558\pm0.00038$ & $0.003342\pm0.00019$ \\*
 & \textbf{CompactRaman--PLS (Ours)} & 96 & $0.008498\pm0.002$ & $0.004602\pm0.00075$ \\*
 & Contiguous binning & 184 & \best{$0.005333\pm0.00081$} & \best{$0.003315\pm0.00045$} \\*
 & CNN pseudo-Voigt & 24 & $0.009702\pm0.0019$ & $0.005305\pm0.00095$ \\
\addlinespace[2pt]
\multirow[t]{6}{=}{\raggedright Bioprocess (Timegate), Glucose} & Raw spectra & 486 & $1.589\pm0.77$ & $0.9343\pm0.47$ \\*
 & RamanPFN-v3~\citep{ramanpfnv3} & 828 & $1.06\pm0.71$ & \best{$0.6223\pm0.34$} \\*
 & \textbf{CompactRaman--PCA (Ours)} & 24 & \best{$1.01\pm0.59$} & $0.6434\pm0.38$ \\*
 & \textbf{CompactRaman--PLS (Ours)} & 8 & $1.647\pm0.86$ & $0.9212\pm0.43$ \\*
 & Contiguous binning & 184 & $1.339\pm0.91$ & $0.7461\pm0.47$ \\*
 & CNN pseudo-Voigt & 368 & $2.458\pm0.8$ & $1.597\pm0.36$ \\
\addlinespace[2pt]
\multirow[t]{6}{=}{\raggedright Bioprocess (Timegate), Acetate} & Raw spectra & 486 & $0.3076\pm0.033$ & $0.1772\pm0.023$ \\*
 & RamanPFN-v3~\citep{ramanpfnv3} & 828 & \best{$0.2707\pm0.05$} & \best{$0.1428\pm0.028$} \\*
 & \textbf{CompactRaman--PCA (Ours)} & 24 & $0.2883\pm0.041$ & $0.1598\pm0.027$ \\*
 & \textbf{CompactRaman--PLS (Ours)} & 8 & $0.3057\pm0.049$ & $0.1535\pm0.012$ \\*
 & Contiguous binning & 184 & $0.3074\pm0.051$ & $0.1649\pm0.031$ \\*
 & CNN pseudo-Voigt & 368 & $0.7415\pm0.1$ & $0.6307\pm0.05$ \\
\addlinespace[2pt]
\multirow[t]{6}{=}{\raggedright Bioprocess (Timegate), Magnesium sulfate} & Raw spectra & 486 & $0.2716\pm0.035$ & $0.1139\pm0.003$ \\*
 & RamanPFN-v3~\citep{ramanpfnv3} & 828 & \best{$0.1368\pm0.023$} & \best{$0.05927\pm0.013$} \\*
 & \textbf{CompactRaman--PCA (Ours)} & 24 & $0.2148\pm0.024$ & $0.08611\pm0.017$ \\*
 & \textbf{CompactRaman--PLS (Ours)} & 8 & $0.1884\pm0.043$ & $0.08913\pm0.021$ \\*
 & Contiguous binning & 184 & $0.2391\pm0.0068$ & $0.09605\pm0.006$ \\*
 & CNN pseudo-Voigt & 368 & $0.2142\pm0.11$ & $0.09411\pm0.022$ \\
\addlinespace[2pt]
\multirow[t]{6}{=}{\raggedright Bioprocess (Tornado), Glucose} & Raw spectra & 3001 & $0.08787\pm0.045$ & $0.03837\pm0.017$ \\*
 & RamanPFN-v3~\citep{ramanpfnv3} & 864 & \best{$0.02923\pm0.0024$} & \best{$0.01912\pm0.00092$} \\*
 & \textbf{CompactRaman--PCA (Ours)} & 24 & $0.06921\pm0.087$ & $0.02652\pm0.024$ \\*
 & \textbf{CompactRaman--PLS (Ours)} & 8 & $0.07776\pm0.09$ & $0.02829\pm0.025$ \\*
 & Contiguous binning & 96 & $0.04705\pm0.026$ & $0.02093\pm0.0099$ \\*
 & CNN pseudo-Voigt & 48 & $0.1823\pm0.28$ & $0.06219\pm0.086$ \\
\addlinespace[2pt]
\multirow[t]{6}{=}{\raggedright Bioprocess (Tornado), Acetate} & Raw spectra & 3001 & \best{$0.006937\pm0.008$} & $0.002992\pm0.0024$ \\*
 & RamanPFN-v3~\citep{ramanpfnv3} & 864 & $0.01029\pm0.0063$ & $0.004296\pm0.002$ \\*
 & \textbf{CompactRaman--PCA (Ours)} & 24 & $0.01795\pm0.024$ & $0.005296\pm0.006$ \\*
 & \textbf{CompactRaman--PLS (Ours)} & 8 & $0.0132\pm0.02$ & $0.004233\pm0.005$ \\*
 & Contiguous binning & 96 & $0.007274\pm0.0046$ & \best{$0.002297\pm0.00072$} \\*
 & CNN pseudo-Voigt & 48 & $0.0144\pm0.021$ & $0.00515\pm0.0061$ \\
\addlinespace[2pt]
\multirow[t]{6}{=}{\raggedright Bioprocess (Tornado), Magnesium sulfate} & Raw spectra & 3001 & $0.03408\pm0.035$ & $0.01499\pm0.012$ \\*
 & RamanPFN-v3~\citep{ramanpfnv3} & 864 & $0.008985\pm0.0036$ & $0.005093\pm0.0014$ \\*
 & \textbf{CompactRaman--PCA (Ours)} & 24 & $0.00792\pm0.0032$ & $0.005091\pm0.0016$ \\*
 & \textbf{CompactRaman--PLS (Ours)} & 8 & $0.02721\pm0.038$ & $0.009736\pm0.011$ \\*
 & Contiguous binning & 96 & $0.008354\pm0.0036$ & $0.005207\pm0.0021$ \\*
 & CNN pseudo-Voigt & 48 & \best{$0.007658\pm0.00056$} & \best{$0.00508\pm0.0005$} \\
\addlinespace[2pt]
\multirow[t]{6}{=}{\raggedright Bioprocess substrates, Phosphate} & Raw spectra & 1870 & $0.5127\pm0.018$ & $0.222\pm0.0062$ \\*
 & RamanPFN-v3~\citep{ramanpfnv3} & 852 & $0.3668\pm0.061$ & $0.1559\pm0.0081$ \\*
 & \textbf{CompactRaman--PCA (Ours)} & 24 & \best{$0.322\pm0.044$} & \best{$0.1269\pm0.0067$} \\*
 & \textbf{CompactRaman--PLS (Ours)} & 8 & $0.349\pm0.048$ & $0.1516\pm0.008$ \\*
 & Contiguous binning & 184 & $0.4043\pm0.016$ & $0.1678\pm0.0039$ \\*
 & CNN pseudo-Voigt & 48 & $0.5442\pm0.098$ & $0.2496\pm0.051$ \\
\addlinespace[2pt]
\multirow[t]{6}{=}{\raggedright Bioprocess substrates, Sulfate} & Raw spectra & 1870 & $0.3543\pm0.016$ & $0.186\pm0.0043$ \\*
 & RamanPFN-v3~\citep{ramanpfnv3} & 852 & $0.3206\pm0.015$ & $0.1645\pm0.006$ \\*
 & \textbf{CompactRaman--PCA (Ours)} & 24 & \best{$0.2531\pm0.016$} & \best{$0.1195\pm0.0055$} \\*
 & \textbf{CompactRaman--PLS (Ours)} & 8 & $0.2993\pm0.0096$ & $0.1406\pm0.0046$ \\*
 & Contiguous binning & 184 & $0.3119\pm0.014$ & $0.156\pm0.0048$ \\*
 & CNN pseudo-Voigt & 48 & $0.4015\pm0.025$ & $0.2053\pm0.021$ \\
\addlinespace[2pt]
\multirow[t]{6}{=}{\raggedright ChEMBL molecules, Energy gap} & Raw spectra & 1901 & $0.01439\pm0.000097$ & $0.01071\pm0.000051$ \\*
 & RamanPFN-v3~\citep{ramanpfnv3} & 864 & $0.01434\pm0.000069$ & $0.01059\pm0.000059$ \\*
 & \textbf{CompactRaman--PCA (Ours)} & 184 & $0.01607\pm0.000087$ & $0.01202\pm0.000071$ \\*
 & \textbf{CompactRaman--PLS (Ours)} & 184 & $0.01675\pm0.000052$ & $0.01267\pm0.000061$ \\*
 & Contiguous binning & 96 & \best{$0.01378\pm0.000099$} & \best{$0.01004\pm0.000034$} \\*
 & CNN pseudo-Voigt & 48 & $0.01802\pm0.00014$ & $0.01373\pm0.00011$ \\
\addlinespace[2pt]
\multirow[t]{6}{=}{\raggedright ChEMBL molecules, HOMO energy} & Raw spectra & 1901 & $0.01061\pm0.000073$ & $0.008069\pm0.000048$ \\*
 & RamanPFN-v3~\citep{ramanpfnv3} & 864 & $0.0109\pm0.000033$ & $0.008208\pm0.000017$ \\*
 & \textbf{CompactRaman--PCA (Ours)} & 184 & $0.01232\pm0.000082$ & $0.009408\pm0.000049$ \\*
 & \textbf{CompactRaman--PLS (Ours)} & 184 & $0.01222\pm0.000076$ & $0.009355\pm0.000033$ \\*
 & Contiguous binning & 96 & \best{$0.01022\pm0.00005$} & \best{$0.007702\pm0.00003$} \\*
 & CNN pseudo-Voigt & 48 & $0.01387\pm0.000078$ & $0.01087\pm0.000041$ \\
\addlinespace[2pt]
\multirow[t]{6}{=}{\raggedright ChEMBL molecules, LUMO energy} & Raw spectra & 1901 & $0.01391\pm0.000013$ & $0.01037\pm0.000026$ \\*
 & RamanPFN-v3~\citep{ramanpfnv3} & 864 & $0.01353\pm0.00002$ & $0.009784\pm0.000015$ \\*
 & \textbf{CompactRaman--PCA (Ours)} & 184 & $0.01608\pm0.000068$ & $0.01175\pm0.000069$ \\*
 & \textbf{CompactRaman--PLS (Ours)} & 184 & $0.0166\pm0.00011$ & $0.01226\pm0.00012$ \\*
 & Contiguous binning & 96 & \best{$0.01302\pm0.00008$} & \best{$0.009402\pm0.000045$} \\*
 & CNN pseudo-Voigt & 48 & $0.0186\pm0.00042$ & $0.01392\pm0.00042$ \\
\addlinespace[2pt]
\multirow[t]{6}{=}{\raggedright ChEMBL molecules, Isotropic polarizability} & Raw spectra & 1901 & $20.76\pm0.55$ & $14.31\pm0.013$ \\*
 & RamanPFN-v3~\citep{ramanpfnv3} & 864 & $29.58\pm0.47$ & $21.26\pm0.035$ \\*
 & \textbf{CompactRaman--PCA (Ours)} & 184 & $31.06\pm0.24$ & $22.31\pm0.24$ \\*
 & \textbf{CompactRaman--PLS (Ours)} & 184 & $28.48\pm0.27$ & $20.4\pm0.24$ \\*
 & Contiguous binning & 96 & \best{$20.29\pm0.43$} & \best{$13.78\pm0.0088$} \\*
 & CNN pseudo-Voigt & 48 & $33.72\pm1.5$ & $24.65\pm0.95$ \\
\addlinespace[2pt]
\multirow[t]{6}{=}{\raggedright ChEMBL molecules, Heat capacity} & Raw spectra & 1901 & \best{$8.284\pm0.028$} & \best{$6.058\pm0.037$} \\*
 & RamanPFN-v3~\citep{ramanpfnv3} & 864 & $11.43\pm0.12$ & $8.468\pm0.12$ \\*
 & \textbf{CompactRaman--PCA (Ours)} & 184 & $12.45\pm0.086$ & $9.271\pm0.097$ \\*
 & \textbf{CompactRaman--PLS (Ours)} & 184 & $11.71\pm0.1$ & $8.739\pm0.068$ \\*
 & Contiguous binning & 96 & $8.512\pm0.021$ & $6.171\pm0.016$ \\*
 & CNN pseudo-Voigt & 48 & $14.18\pm0.098$ & $10.77\pm0.13$ \\
\addlinespace[2pt]
\multirow[t]{6}{=}{\raggedright ChEMBL molecules, Total dipole moment} & Raw spectra & 1901 & $2.357\pm0.021$ & $1.882\pm0.024$ \\*
 & RamanPFN-v3~\citep{ramanpfnv3} & 864 & $2.194\pm0.0054$ & $1.711\pm0.0074$ \\*
 & \textbf{CompactRaman--PCA (Ours)} & 184 & $2.294\pm0.0022$ & $1.795\pm0.0072$ \\*
 & \textbf{CompactRaman--PLS (Ours)} & 184 & $2.298\pm0.007$ & $1.797\pm0.0011$ \\*
 & Contiguous binning & 96 & \best{$2.185\pm0.0024$} & \best{$1.71\pm0.0018$} \\*
 & CNN pseudo-Voigt & 48 & $2.415\pm0.013$ & $1.901\pm0.011$ \\
\addlinespace[2pt]
\multirow[t]{6}{=}{\raggedright \textit{E. coli} fermentation (acetate)} & Raw spectra & 1870 & $0.1679\pm0.05$ & $0.09756\pm0.023$ \\*
 & RamanPFN-v3~\citep{ramanpfnv3} & 852 & $0.1116\pm0.031$ & $0.05885\pm0.012$ \\*
 & \textbf{CompactRaman--PCA (Ours)} & 24 & \best{$0.1095\pm0.036$} & \best{$0.05602\pm0.013$} \\*
 & \textbf{CompactRaman--PLS (Ours)} & 8 & $0.1401\pm0.028$ & $0.06605\pm0.0079$ \\*
 & Contiguous binning & 368 & $0.148\pm0.055$ & $0.08598\pm0.028$ \\*
 & CNN pseudo-Voigt & 184 & $0.215\pm0.025$ & $0.1279\pm0.013$ \\
\addlinespace[2pt]
\multirow[t]{6}{=}{\raggedright \textit{E. coli} metabolites, Glucose} & Raw spectra & 594 & $0.5042\pm0.067$ & $0.3169\pm0.025$ \\*
 & RamanPFN-v3~\citep{ramanpfnv3} & 816 & $0.4672\pm0.013$ & $0.2912\pm0.017$ \\*
 & \textbf{CompactRaman--PCA (Ours)} & 8 & \best{$0.3198\pm0.024$} & \best{$0.1473\pm0.0042$} \\*
 & \textbf{CompactRaman--PLS (Ours)} & 8 & $0.4152\pm0.03$ & $0.2003\pm0.0049$ \\*
 & Contiguous binning & 48 & $0.3584\pm0.032$ & $0.204\pm0.0066$ \\*
 & CNN pseudo-Voigt & 368 & $0.6761\pm0.038$ & $0.4579\pm0.021$ \\
\addlinespace[2pt]
\multirow[t]{6}{=}{\raggedright \textit{E. coli} metabolites, Sodium acetate} & Raw spectra & 594 & $0.1326\pm0.0036$ & $0.09107\pm0.0026$ \\*
 & RamanPFN-v3~\citep{ramanpfnv3} & 816 & $0.1183\pm0.0015$ & $0.07856\pm0.0029$ \\*
 & \textbf{CompactRaman--PCA (Ours)} & 8 & \best{$0.06695\pm0.004$} & \best{$0.03431\pm0.0025$} \\*
 & \textbf{CompactRaman--PLS (Ours)} & 8 & $0.08226\pm0.013$ & $0.04013\pm0.0074$ \\*
 & Contiguous binning & 48 & $0.09544\pm0.0028$ & $0.05971\pm0.0024$ \\*
 & CNN pseudo-Voigt & 368 & $0.2114\pm0.027$ & $0.1594\pm0.026$ \\
\addlinespace[2pt]
\multirow[t]{6}{=}{\raggedright \textit{E. coli} metabolites (Dig4Bio), Glucose} & Raw spectra & 1869 & $0.7982\pm0.092$ & $0.5702\pm0.027$ \\*
 & RamanPFN-v3~\citep{ramanpfnv3} & 852 & $0.7676\pm0.076$ & $0.5005\pm0.029$ \\*
 & \textbf{CompactRaman--PCA (Ours)} & 8 & \best{$0.6269\pm0.12$} & \best{$0.3534\pm0.022$} \\*
 & \textbf{CompactRaman--PLS (Ours)} & 8 & $0.7972\pm0.016$ & $0.5296\pm0.058$ \\*
 & Contiguous binning & 368 & $0.7486\pm0.095$ & $0.5257\pm0.043$ \\*
 & CNN pseudo-Voigt & 184 & $1.101\pm0.016$ & $0.7674\pm0.072$ \\
\addlinespace[2pt]
\multirow[t]{6}{=}{\raggedright \textit{E. coli} metabolites (Dig4Bio), Sodium acetate} & Raw spectra & 1869 & $0.2036\pm0.036$ & $0.152\pm0.017$ \\*
 & RamanPFN-v3~\citep{ramanpfnv3} & 852 & $0.1701\pm0.02$ & $0.1083\pm0.018$ \\*
 & \textbf{CompactRaman--PCA (Ours)} & 8 & \best{$0.1399\pm0.026$} & \best{$0.09537\pm0.018$} \\*
 & \textbf{CompactRaman--PLS (Ours)} & 8 & $0.2093\pm0.022$ & $0.1413\pm0.014$ \\*
 & Contiguous binning & 368 & $0.1852\pm0.024$ & $0.1328\pm0.016$ \\*
 & CNN pseudo-Voigt & 184 & $0.4021\pm0.04$ & $0.3353\pm0.033$ \\
\addlinespace[2pt]
\multirow[t]{6}{=}{\raggedright \textit{E. coli} metabolites (Dig4Bio), Magnesium acetate} & Raw spectra & 1869 & $0.247\pm0.03$ & $0.1833\pm0.018$ \\*
 & RamanPFN-v3~\citep{ramanpfnv3} & 852 & $0.2253\pm0.006$ & $0.1462\pm0.0089$ \\*
 & \textbf{CompactRaman--PCA (Ours)} & 8 & \best{$0.1797\pm0.018$} & \best{$0.1002\pm0.011$} \\*
 & \textbf{CompactRaman--PLS (Ours)} & 8 & $0.2685\pm0.027$ & $0.1592\pm0.018$ \\*
 & Contiguous binning & 368 & $0.2182\pm0.0076$ & $0.1616\pm0.0079$ \\*
 & CNN pseudo-Voigt & 184 & $0.4055\pm0.012$ & $0.3127\pm0.014$ \\
\addlinespace[2pt]
\multirow[t]{6}{=}{\raggedright Fuel (benchtop)} & Raw spectra & 961 & $0.8501\pm0.34$ & $0.4435\pm0.08$ \\*
 & RamanPFN-v3~\citep{ramanpfnv3} & 820 & $0.8197\pm0.26$ & $0.4105\pm0.046$ \\*
 & \textbf{CompactRaman--PCA (Ours)} & 24 & $0.9203\pm0.39$ & $0.4533\pm0.1$ \\*
 & \textbf{CompactRaman--PLS (Ours)} & 24 & \best{$0.675\pm0.021$} & $0.4156\pm0.023$ \\*
 & Contiguous binning & 24 & $0.7608\pm0.28$ & \best{$0.4099\pm0.032$} \\*
 & CNN pseudo-Voigt & 8 & $1.09\pm0.35$ & $0.5946\pm0.082$ \\
\addlinespace[2pt]
\multirow[t]{6}{=}{\raggedright Fuel (handheld)} & Raw spectra & 1901 & \best{$0.7519\pm0.46$} & $0.3692\pm0.11$ \\*
 & RamanPFN-v3~\citep{ramanpfnv3} & 864 & $0.8837\pm0.49$ & $0.4487\pm0.14$ \\*
 & \textbf{CompactRaman--PCA (Ours)} & 24 & $0.8973\pm0.54$ & $0.445\pm0.15$ \\*
 & \textbf{CompactRaman--PLS (Ours)} & 96 & $0.8141\pm0.39$ & $0.4108\pm0.061$ \\*
 & Contiguous binning & 368 & $0.7675\pm0.43$ & \best{$0.3672\pm0.091$} \\*
 & CNN pseudo-Voigt & 24 & $0.8971\pm0.43$ & $0.4903\pm0.15$ \\
\addlinespace[2pt]
\multirow[t]{6}{=}{\raggedright High-SNR sugars, Sucrose} & Raw spectra & 2000 & $0.0006956\pm0.00021$ & $0.0004258\pm0.000046$ \\*
 & RamanPFN-v3~\citep{ramanpfnv3} & 852 & \best{$0.0003566\pm0.000066$} & \best{$0.000218\pm0.000019$} \\*
 & \textbf{CompactRaman--PCA (Ours)} & 184 & $0.001857\pm0.00055$ & $0.000508\pm0.0000047$ \\*
 & \textbf{CompactRaman--PLS (Ours)} & 8 & $0.004005\pm0.000027$ & $0.0004857\pm0.000017$ \\*
 & Contiguous binning & 368 & $0.0004428\pm0.000004$ & $0.0003438\pm0.000013$ \\*
 & CNN pseudo-Voigt & 184 & $0.01097\pm0.0017$ & $0.001797\pm0.00019$ \\
\addlinespace[2pt]
\multirow[t]{6}{=}{\raggedright High-SNR sugars, Fructose} & Raw spectra & 2000 & $0.0008949\pm0.00036$ & $0.0004444\pm0.000074$ \\*
 & RamanPFN-v3~\citep{ramanpfnv3} & 852 & $0.004321\pm0.00058$ & $0.0004964\pm0.000018$ \\*
 & \textbf{CompactRaman--PCA (Ours)} & 184 & $0.001192\pm0.0002$ & $0.0004369\pm0.000023$ \\*
 & \textbf{CompactRaman--PLS (Ours)} & 8 & $0.003726\pm0.00087$ & $0.0004289\pm0.000051$ \\*
 & Contiguous binning & 368 & \best{$0.0004419\pm0.00004$} & \best{$0.0003231\pm0.000033$} \\*
 & CNN pseudo-Voigt & 184 & $0.01203\pm0.0052$ & $0.001742\pm0.00041$ \\
\addlinespace[2pt]
\multirow[t]{6}{=}{\raggedright High-SNR sugars, Maltose} & Raw spectra & 2000 & $0.00164\pm0.00045$ & $0.0008363\pm0.00016$ \\*
 & RamanPFN-v3~\citep{ramanpfnv3} & 852 & $0.001531\pm0.00052$ & \best{$0.0003256\pm0.000033$} \\*
 & \textbf{CompactRaman--PCA (Ours)} & 184 & \best{$0.0007177\pm0.0003$} & $0.0003857\pm0.000046$ \\*
 & \textbf{CompactRaman--PLS (Ours)} & 8 & $0.0007486\pm0.00032$ & $0.0003379\pm0.000028$ \\*
 & Contiguous binning & 368 & $0.001344\pm0.00068$ & $0.0005168\pm0.000072$ \\*
 & CNN pseudo-Voigt & 184 & $0.01446\pm0.0035$ & $0.002619\pm0.00097$ \\
\addlinespace[2pt]
\multirow[t]{6}{=}{\raggedright High-SNR sugars, Glucose} & Raw spectra & 2000 & $0.003818\pm0.00021$ & $0.00186\pm0.00006$ \\*
 & RamanPFN-v3~\citep{ramanpfnv3} & 852 & $0.001196\pm0.00062$ & $0.0003618\pm0.00011$ \\*
 & \textbf{CompactRaman--PCA (Ours)} & 184 & \best{$0.0006236\pm0.00019$} & $0.0003975\pm0.000022$ \\*
 & \textbf{CompactRaman--PLS (Ours)} & 8 & $0.0007322\pm0.00034$ & \best{$0.0003174\pm0.000033$} \\*
 & Contiguous binning & 368 & $0.002339\pm0.00065$ & $0.0009265\pm0.00017$ \\*
 & CNN pseudo-Voigt & 184 & $0.01447\pm0.0014$ & $0.002421\pm0.00064$ \\
\addlinespace[2pt]
\multirow[t]{6}{=}{\raggedright Low-SNR sugars, Sucrose} & Raw spectra & 2000 & $0.009913\pm0.00017$ & $0.006412\pm0.00011$ \\*
 & RamanPFN-v3~\citep{ramanpfnv3} & 852 & $0.007666\pm0.0058$ & $0.0007067\pm0.00033$ \\*
 & \textbf{CompactRaman--PCA (Ours)} & 184 & $0.003806\pm0.0015$ & $0.0005647\pm0.000085$ \\*
 & \textbf{CompactRaman--PLS (Ours)} & 8 & $0.005162\pm0.0027$ & \best{$0.0005526\pm0.00013$} \\*
 & Contiguous binning & 368 & \best{$0.003633\pm0.00032$} & $0.0008312\pm0.0000097$ \\*
 & CNN pseudo-Voigt & 96 & $0.01642\pm0.0079$ & $0.001967\pm0.00063$ \\
\addlinespace[2pt]
\multirow[t]{6}{=}{\raggedright Low-SNR sugars, Fructose} & Raw spectra & 2000 & $0.009836\pm0.00028$ & $0.006476\pm0.00015$ \\*
 & RamanPFN-v3~\citep{ramanpfnv3} & 852 & $0.0044\pm0.0043$ & \best{$0.0005857\pm0.00035$} \\*
 & \textbf{CompactRaman--PCA (Ours)} & 184 & $0.007536\pm0.0064$ & $0.0007653\pm0.00033$ \\*
 & \textbf{CompactRaman--PLS (Ours)} & 8 & $0.0105\pm0.0096$ & $0.0007242\pm0.00041$ \\*
 & Contiguous binning & 368 & \best{$0.003464\pm0.00089$} & $0.0008464\pm0.00012$ \\*
 & CNN pseudo-Voigt & 96 & $0.01423\pm0.00018$ & $0.00184\pm0.00023$ \\
\addlinespace[2pt]
\multirow[t]{6}{=}{\raggedright Low-SNR sugars, Maltose} & Raw spectra & 2000 & $0.01702\pm0.0002$ & $0.01244\pm0.00042$ \\*
 & RamanPFN-v3~\citep{ramanpfnv3} & 852 & $0.007245\pm0.0011$ & $0.0009149\pm0.000089$ \\*
 & \textbf{CompactRaman--PCA (Ours)} & 184 & \best{$0.004337\pm0.00092$} & \best{$0.000599\pm0.00011$} \\*
 & \textbf{CompactRaman--PLS (Ours)} & 8 & $0.005722\pm0.002$ & $0.000599\pm0.000099$ \\*
 & Contiguous binning & 368 & $0.009057\pm0.00033$ & $0.003321\pm0.000041$ \\*
 & CNN pseudo-Voigt & 96 & $0.01457\pm0.0022$ & $0.002227\pm0.0001$ \\
\addlinespace[2pt]
\multirow[t]{6}{=}{\raggedright Low-SNR sugars, Glucose} & Raw spectra & 2000 & $0.02062\pm0.00098$ & $0.01627\pm0.001$ \\*
 & RamanPFN-v3~\citep{ramanpfnv3} & 852 & $0.01085\pm0.00056$ & $0.002862\pm0.00014$ \\*
 & \textbf{CompactRaman--PCA (Ours)} & 184 & \best{$0.004609\pm0.0013$} & \best{$0.0008238\pm0.00005$} \\*
 & \textbf{CompactRaman--PLS (Ours)} & 8 & $0.007582\pm0.0033$ & $0.00094\pm0.00017$ \\*
 & Contiguous binning & 368 & $0.01242\pm0.00075$ & $0.005376\pm0.00035$ \\*
 & CNN pseudo-Voigt & 96 & $0.01374\pm0.0028$ & $0.002681\pm0.00084$ \\
\addlinespace[2pt]
\bottomrule
\end{longtable}
}

\end{document}